\documentclass[preprint,12pt]{elsarticle}

\usepackage{amssymb}
\usepackage{amsmath}

\usepackage{booktabs}
\usepackage{multicol}
\usepackage{multirow}
\usepackage{graphicx}
\usepackage{color}
\usepackage{url}
\usepackage{subcaption}
\usepackage{pifont}
\usepackage{xcolor}
\usepackage{makecell}
\usepackage[normalem]{ulem}
\usepackage{tabularx}
\usepackage{wrapfig}

\newcommand{\revise}[1]{{#1}}

\journal{Neurocomputing}

\begin{document}

\begin{frontmatter}



\title{
Overcoming Replay in Online Continual Self-Supervised Learning via Multi-Patch Representations
}


\author[pisa]{Giacomo Cignoni} 
\author[pisa]{Andrea Cossu}
\author[cvc]{Alexandra Gomez-Villa}
\author[cvc]{Joost van de Weijer}
\author[pisa]{Antonio Carta}

\affiliation[pisa]{organization={Department of Computer Science, University of Pisa},
            addressline={Largo B. Pontecorvo, 3}, 
            city={Pisa},
            postcode={56127}, 
            country={Italy}}
\affiliation[cvc]{organization={Computer Vision Center},
            addressline={Edifici O, Campus UAB}, 
            city={Bellaterra (Cerdanyola)},
            postcode={08193}, 
            state={Barcelona},
            country={Spain}}

\begin{abstract}


Online Continual Learning methods train a model on a non-stationary data stream in a single pass, with access to only a few examples at each step. To mitigate catastrophic forgetting in this setting, most approaches rely on replay strategies. However, in applications with strict privacy regulations the usage of replay is forbidden. To address this limitation, we propose Continual MultiPatches (CMP), an effective plug-in for existing Self-Supervised Learning (SSL) strategies that avoids the use of replay samples. CMP generates multiple patches from a single example and projects them into a shared feature space, where patches coming from the same example are pushed together without collapsing into a single point.
Enforcing multi-patch relationships improves convergence and creates a robust latent space, compared to conventional SSL losses.
Through extensive evaluation on Online Continual Learning benchmarks, CMP surpasses replay and other SSL-based strategies, with the same restricted budget across methods.
These results challenge the role of replay as a go-to solution for Online Continual Learning. Code available at \url{https://github.com/giacomo-cgn/cmp}
\end{abstract}




\end{frontmatter}



\section{Introduction}

The goal of Continual Learning (CL) is the continuous adaptation of a learner to non-stationary streams while accumulating knowledge \cite{MCCLOSKEY1989109, hadsell2020embracing, rebuffi2017icarl, kirkpatrick2017ewc}. In this paper, we focus on the combination of three desiderata, which remains unexplored by state-of-the-art CL methods: fast adaptation in an online stream, learning without explicit supervision, and no access to replay.

Recently, there has been a growing interest in Online CL \cite{parisi2020online, mai2021onlinesurv}, a challenging scenario in which the model sees the data in a single pass. At each timestep, the model has access only to a small minibatch of data, which naturally limits the computational budget and requires models to converge quickly with minimal data.
Due to privacy regulations and storage constraints, exemplar-free CL~\cite{goswami2024resurrecting, gomez2024exemplar} has attracted increasing attention in recent years.
However, the absence of stored exemplars does not necessarily imply the absence of persistent data-derived memory: methods may instead retain prototypes, class statistics, or generative models, even in online or boundary-free scenarios~\cite{wei2023onpro, he2024dyson}.
In this work, we consider the more restrictive \emph{memory-and-replay-free} setting in which previously observed samples are neither stored, replayed nor generated and no explicit prototype or statistical memory is maintained.

Until now, most research in Online CL has focused on supervised methods.
However, this assumption may be unrealistic since for many real-world applications labels are not immediately available. 
Self-Supervised Learning (SSL)~\cite{chen2020simclr, ericsson2022sslintro} has emerged as an effective paradigm for training deep neural networks from unlabeled data.
The main drawback of SSL methods is their high computational cost, leading to methods that are slow to converge and require large minibatch sizes.

In this paper, we explore Online Continual Self-Supervised Learning (OCSSL)~\cite{yu2023scale, cignoni2025cla, cignoni2026solar}, the problem of training SSL method from scratch in an Online CL scenario~\cite{mai2021onlinesurv}. 
Unlike supervised CL, continual SSL is characterized by the fact that forgetting plays a reduced role~\cite{cossu2022pretraining}. This is especially true in OCSSL~\cite{cignoni2025cla}, where fast adaptation (plasticity) becomes paramount, as even FIFO replay buffers--strongly biased towards the present experience--achieve competitive results~\cite{cignoni2025cla}.
Thus, the role of replay shifts from preventing forgetting to extending the small online minibatch, thereby increasing the computation at each step--a function that remains critical given the need for improved convergence in the constrained online stream.
This suggests that replay may not be essential for OCSSL, motivating the development of alternative replay-free strategies that are compatible with privacy-critical settings.

Recent work~\cite{chen2022bagssl, tong2023emp} introduced the concept of extracting multiple patches from a single image in SSL, with the aim of speeding up the training process. 
We extend these findings to the stricter conditions of OCSSL by introducing Continual MultiPatch (CMP), a formulation that allows SSL methods~\cite{gui2023sslsurvey} to employ multiple augmented patches in a Continual scenario.


CMP operates in the \emph{memory-and-replay-free} scenario, without requiring replay or an external memory buffer to store previous exemplars, prototypes or data-derived statistics, with advantages for scalability and data privacy.
Our experiments on challenging class-incremental Online CL benchmarks show that CMP is able to surpass the performance of replay-based and replay-free strategies under a restricted computational budget.

This paper extends our earlier work presented at ESANN 2025~\cite{cignoni2025cmp} by significantly expanding both conceptual and empirical contributions. Specifically, we provide a more rigorous formulation of the OCSSL scenario, refine the CMP definition to improve precision and conciseness, and broaden the scope of the CMP framework by extending it to both SimCLR and Masked Autoencoders. In addition, we include new experimental results for both methods on incremental CIFAR100~\cite{krizhevsky2009cifar}, ImageNet-100~\cite{deng2009imagenet} and CLEAR100~\cite{lin2021clear} benchmarks, as well as ablation and analysis of training times, offering a considerably more complete evaluation of the proposed approach.

\begin{figure}[t]
    \centering
    \includegraphics[width=1\linewidth]{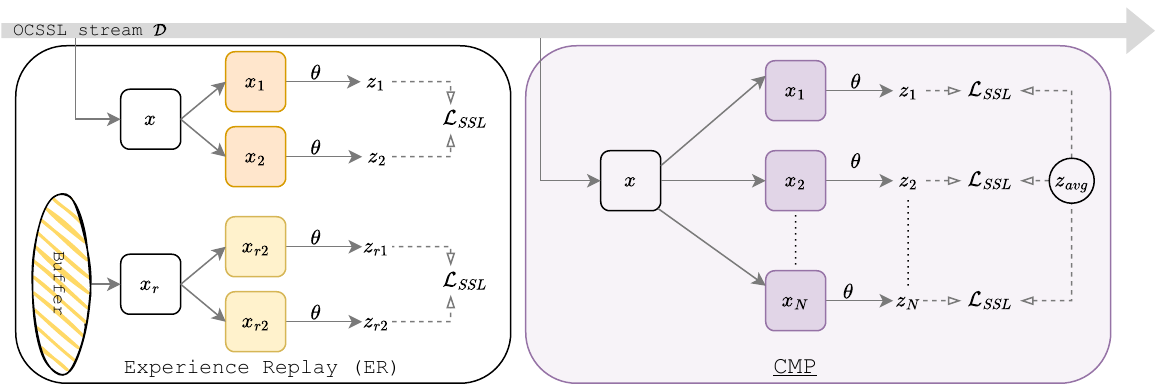}
    \caption{Comparison between ER (left) and CMP (right) in OCSSL. While ER requires an external memory buffer, CMP only requires the current example $x$. 
    }
    \label{fig:cmp}
\end{figure}

\section{Related Work}
\paragraph{Self-Supervised Learning} In recent years, SSL has gained significant popularity as an effective paradigm for learning transferable representations from unlabeled data~\cite{jing2020selfsupervised, ericsson2022sslintro, gui2023sslsurvey}.
Models are trained using pretext tasks that encourage the extraction of invariant structure, and are typically evaluated via linear probing~\cite{alain2018probing} on downstream tasks.
A popular class of SSL methods is \emph{instance discrimination}~\cite{ericsson2022sslintro}: those SSL methods are characterized by using a pretext task that enforces two augmented views of the same sample to be similar in the feature space. This is achieved via a contrastive loss~\cite{chen2020simclr, he2020moco}, using a momentum-updated teacher~\cite{grill2020byol, caron2021dino, he2020moco}, additional projector heads~\cite{chen2020simsiam}, clustering loss~\cite{caron2021swav} or redundancy reduction~\cite{bardes2022vicreg}.
BagSSL~\cite{chen2022bagssl} and EMP-SSL~\cite{tong2023emp} extend this concept and enforce feature space similarity between multiple augmented patches of the same image instead of the conventional two, to speed up convergence.
Other families of SSL methods exist beyond instance discrimination, such as those using augmentation prediction as a pretext task~\cite{gidaris2018rotnet} or using a reconstruction objective~\cite{he2021mae, bao2022beit}.
More broadly, representation learning has also explored non-parametric organization around latent sub-centroids~\cite{wang2023visual} and structural and temporal consistency for self-supervised video correspondence~\cite{qin2023reformulating}.

\paragraph{Continual Learning} CL studies how models can sequentially acquire knowledge from evolving data distributions while mitigating catastrophic forgetting~\cite{MCCLOSKEY1989109, parisi2019continual, wang2023comprehensive}.
Prior work commonly distinguishes between class-incremental regimes, where new classes appear over time~\cite{rebuffi2017icarl}, and domain-incremental regimes, where the label space remains fixed but the input distribution shifts~\cite{vandeven2019scenarios}.
Online CL~\cite{mai2021onlinesurv, lopezpaz2022gem} considers streams of small minibatches arriving in a single pass; in boundary-free settings, distribution changes are additionally not explicitly signaled~\cite{aljundi2019taskfree}.
Many supervised Online CL approaches rely on replay~\cite{soutifcormerais2023comprehensive}, combined with contrastive objectives~\cite{mai2021scr}, knowledge distillation~\cite{buzzega2020der}, regularization~\cite{urettini2025online}, or prototype-based objectives.
For example, OnPro~\cite{wei2023onpro} constructs class prototypes from incoming and replayed minibatches while maintaining an exemplar buffer, demonstrating that prototype learning is compatible with single-pass processing.

Exemplar-free class-incremental learning (EFCIL) avoids retaining past input samples, but can preserve explicit summaries of their representations. Recent methods address representation drift through feature consolidation and prototype compensation (EFC~\cite{magistri2024efc}), adaptation of class means and covariances (AdaGauss~\cite{rypesc2024adagauss}), and bidirectional alignment with cycle consistency (BiCyc~\cite{xu2026bycic}). These approaches illustrate an important distinction: eliminating raw exemplars does not necessarily eliminate persistent statistical memory or replay through synthetic features. Moreover, their supervised class-indexed summaries cannot be constructed under OCSSL's lack of labels.

A complementary direction exploits pretrained representations instead of training from scratch. DYSON~\cite{he2024dyson} combines a pretrained feature extractor with incrementally updated class prototypes and feature-geometry alignment in online class-incremental setting, without an exemplar buffer.
This proves the feasibility of an online exemplar-free prototype-based strategy, at the expense of needing a pretrained network.
Parameter-efficient CL methods, including InfLoRA~\cite{liang2024inflora}, SD-LoRA~\cite{wu2025sdlora}, and CL-LoRA~\cite{he2025cllora}, likewise adapt pretrained models through low-rank updates, with method-dependent auxiliary state and memory mechanisms. Continual vision-language approaches such as C-CLIP~\cite{liu2025cclip} exploit multimodal priors, while GIFT~\cite{wu2025gift} additionally uses synthetic data to revisit prior knowledge.
In an unsupervised setting, ProtoDepth~\cite{rim2025protodepth} learns domain-specific prototype sets for continual depth completion using a frozen pretrained model. Although its task and protocol differ from OCSSL, it demonstrates that the absence of labels does not inherently exclude prototype learning.

\begin{table}[h]
    \centering
    \caption{Positioning of CMP with respect to related CL
    settings. CMP is the only method capable of operating in the OCSSL scenario without reliance on any persistent memory requirements.}
    \label{tab:cl_assumptions}
    \resizebox{\linewidth}{!}{%
    \begin{tabular}{lccccc}
        \toprule
        \textbf{Method}
        & \makecell{\textbf{Unlabeled}\\\textbf{learning}}
        & \makecell{\textbf{Single-pass}\\\textbf{stream}}
        & \makecell{\textbf{Boundary-free}\\\textbf{training}}
        & \makecell{\textbf{Training}\\\textbf{from scratch}}
        & \makecell{\textbf{Persistent data-derived}\\\textbf{memory}} \\
        \midrule

        DYSON \cite{he2024dyson}
        & \ding{55} & \ding{51} & \ding{51} & \ding{55}
        & \makecell{Class prototypes and\\running feature statistics} \\

        \cmidrule(lr){1-6}
        Statistical EFCIL
        \cite{magistri2024efc,rypesc2024adagauss,xu2026bycic}
        & \ding{55} & \ding{55} & \ding{55} & \ding{51}
        & \makecell{Prototypes/class\\statistics} \\

        \cmidrule(lr){1-6}
        PEFT-based CL
        \cite{liang2024inflora,wu2025sdlora,he2025cllora}
        & \ding{55} & \ding{55} & \ding{55} & \ding{55}
        & \makecell{Adapters/exemplars/\\
          /prototypes} \\

        \cmidrule(lr){1-6}
        ProtoDepth \cite{rim2025protodepth}
        & \ding{51} & \ding{55} & \ding{55} & \ding{55}
        & \makecell{Domain prototypes\\and descriptors} \\

        \cmidrule(lr){1-6}
        OnPro \cite{wei2023onpro}
        & \ding{55} & \ding{51} & \ding{55} & \ding{51}
        & \makecell{Raw exemplars\\(transient prototypes)} \\

        \cmidrule(lr){1-6}
        Replay-based OCSSL
        \cite{purushwalkam2022minred,yu2023scale,cignoni2025cla}
        & \ding{51} & \ding{51} & \ding{51} & \ding{51}
        & Raw exemplars \\

        \cmidrule(lr){1-6}
        \textbf{CMP (ours)}
        & \ding{51} & \ding{51} & \ding{51} & \ding{51}
        & \textbf{None} \\
        \bottomrule
    \end{tabular}%
    }
\end{table}

\paragraph{OCSSL} Several continual SSL methods~\cite{fini2022cassle, gomezvilla2022pfr, cha2023sycon, gomezvilla2023pocon} are developed for offline, task-organized training. Their use of task-boundary operations, such as creating frozen reference encoders for distillation, prevents their direct application to our boundary-free stream without modification.
A few recent works have explored the OCSSL scenario, notably MinRed~\cite{purushwalkam2022minred}, CLA~\cite{cignoni2025cla} and SCALE~\cite{yu2023scale}.
These methods use replay to supplement the small incoming minibatches.
CMP, instead,  differing from previous methods, can be considered \emph{memory-and-replay-free}, as neither does it includes replay samples during training nor prototype or distributional memory.
Only the learner state required by the underlying SSL method persists, including model parameters, optimizer state, and, where applicable, a momentum encoder.
Table~\ref{tab:cl_assumptions} summarizes the distinct supervision, stream, pretraining, and memory assumptions, positioning these broader CL approaches in the context of our own OCSSL scenario.

\section{Problem Setting}
\begin{figure}[t]
    \centering
    \includegraphics[width=1\linewidth]{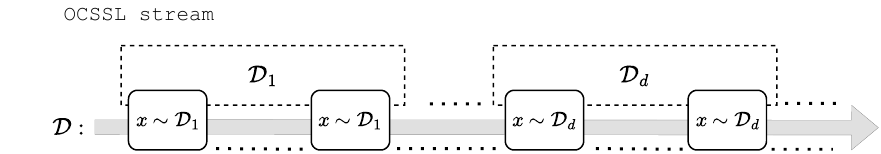}
    \caption{Illustration of the OCSSL data stream, where the model observes a one-pass sequence of small minibatches $x$ drawn from evolving distributions $\mathcal{D}_d$.}
    \label{fig:stream}
\end{figure}
In SSL, the goal is to train a feature extractor $\theta: \mathcal{X} \rightarrow \mathcal{F}$ to map inputs \(x \in \mathcal{X}\) to latent representations \(z \in \mathcal{F}\)~\cite{ericsson2022sslintro}.
In our OCSSL scenario the model faces a non-stationary one-pass stream of data $\mathcal{D}$, following the online CL paradigm~\cite{mai2021onlinesurv, lopezpaz2022gem}.
Figure~\ref{fig:stream} provides an illustration of the OCSSL data stream.
At a broader scale, non-stationarity is introduced by having a sequence of different data distributions $\mathcal{D} = (\mathcal{D}_1, \mathcal{D}_2, \ldots)$; the change in distribution is not explicitly signaled, resulting in a boundary-free scenario~\cite{aljundi2019taskfree}.
We consider both class-incremental distributions \cite{rebuffi2017icarl}, where drifts between $\mathcal{D}_d$ and $\mathcal{D}_{d+1}$ introduce examples sampled from unseen classes, and domain-incremental distributions~\cite{vandeven2019scenarios}, where the label space remains the same, but the input space shifts. 
At a finer scale, at each step the model receives from the stream a minibatch $x \sim \mathcal{D}_d$ of small size $B$ (e.g., usually from $1$ to around $10$).
Being a self-supervised setting, each received $x$ is unlabeled. 
Unless saved in a buffer, the current minibatch becomes inaccessible once processing advances to the next one, due to the nature of the one-pass online stream.

\section{Continual MultiPatches} \label{sec:method}
The challenges of the OCSSL scenario -- having a one-pass continual stream with small incoming minibatches -- require injecting fast adaptation capabilities into SSL models, which are typically slow to converge~\cite{koccyiugit2023acceleratingssl}.
For these reasons, we adapt previous works on SSL multi-patch representations~\cite{tong2023emp, chen2022bagssl} to this scenario, by proposing Continual MultiPatches, an add-on strategy for SSL methods that allows them to converge fast in OCSSL.
CMP is i) replay-free, ii) does not require knowledge about boundaries in the stream and iii) is easily applicable on top of most existing SSL strategies.
As shown in Figure \ref{fig:cmp}, CMP extracts a set of $N$ patches $x^1, ..., x^N$ by applying different transformations to the original sample $x$.
Then, given an encoder network $\theta$, CMP computes the latent representations $z^1, ...z^N$ for each patch: $z^i = \theta(x^i)$.
Let us call $\mathcal{L}_\textit{SSL}$ the loss of the underlying instance discrimination SSL method, then CMP loss reads:

\begin{equation}
\label{eq:general}
\mathcal{L}_\textit{CMP} = \sum_{i=1}^N \mathcal{L}_\textit{SSL} (z^i) + \beta\mathcal{L}_{TCR}([z^1, ..., z^N]) \ ,
\end{equation}
where $\mathcal{L}_\textit{SSL} (z^i)$ is a variation of the original SSL loss that also enforces multipatch relationships,
$\beta$ is a scalar hyperparameter, and $\mathcal{L}_\textit{TCR}$ is Total Coding Rate loss~\cite{ma2007datacoding,yu2020mcr,tong2023emp}, defined as: 
\begin{equation}
\label{eq:tcr_loss}
    \mathcal{L}_\textit{TCR}([z^1, ..., z^N] = Z) = - \frac{1}{2} \log \det \left(\textit{I} + \frac{d}{b\epsilon^2}ZZ^\top \right) \ ,
\end{equation}
where $b$ is the batch size, $\epsilon>0$ a chosen size of distortion, and $d$ the dimension of the feature vectors. 
Unlike previous works~\cite{tong2023emp}, our formulation of the multipatch loss grants modularity with respect to the SSL loss, and, to our knowledge, we are the first to combine it with a TCR loss in a continual setting.

\subsection{CMP with Instance Discrimination SSL Methods}
Typical instance discrimination loss compares the feature space representation of a pair of augmented views of the same sample, resulting in enforcing a binary relationship.
When extracting $N$ patches from the same image, instead, each instance is jointly related to all others: the strength of CMP resides in enforcing an N-ary relationship among the set of $N$ patches, capturing higher-order structural dependencies when compared to simpler binary relations.
This makes the loss more informative and, thus, improves convergence quality and speed.
No additional computational burden derives from CMP loss as the N-ary relationship is not calculated using pairwise comparisons, but approximated by comparing each view with their average.

We now describe the application of CMP to three popular SSL methods: SimSiam~\cite{chen2020simsiam}, BYOL \cite{grill2020byol} and SimCLR~\cite{chen2020simclr}.

\paragraph{SimSiam-CMP}
SimSiam uses an additional projector network, called the \textit{predictor} $P$, to further project the two representations $z^1, z^2$, such that $p^1=P(z^1), \ p^2=P(z^2)$. Given the cosine similarity function $S_C$, SimSiam loss reads:
\begin{equation}
    \mathcal{L}_\textit{SimSiam} = -S_C(\texttt{stopgradient}(z^1), p^2) -S_C(\texttt{stopgradient}(z^2), p^1) \ ,
\end{equation}
where representation collapse is avoided by preventing gradient flow through $z^1$ and $z^2$. We design SimSiam-CMP, which applies our CMP on top of SimSiam, with the following loss:
\begin{equation}
    \mathcal{L}_\textit{SimSiam-CMP} = \sum_{i=1}^N -S_C(\texttt{stopgradient}(z^\textit{avg}), p^i) + \beta\mathcal{L}_{TCR}([z^1, ..., z^N]) \ .
\end{equation}

\paragraph{BYOL-CMP} Like SimSiam, BYOL also uses the predictor $P$. BYOL keeps a copy of the encoder $\theta$, called $\theta'$, updated via the Exponential Moving Average (EMA) of $\theta$ weights. Given $z'^1, z'^2$ the representations extracted with $\theta'$, BYOL loss is defined as follows:
\begin{equation}
    \mathcal{L}_\textit{BYOL} = \text{MSE}(\bar{z}'^1, \bar{p}^2) + \text{MSE}(\bar{z}'^2, \bar{p}^1) \ ,
\end{equation}
where MSE is the mean squared error and $\overline{z}_1'$, $\overline{z}_2'$, $\overline{p}_1$, $\bar{p}^2$ are the $\ell_2$-normalized $z'^1$, $z'^2$, $p^1$, $p^2$, respectively.
We adopt the same approach as for SimSiam and propose BYOL-CMP with the following loss:
\begin{equation}
        \mathcal{L}_\textit{BYOL-CMP} = \sum_{i=1}^N \text{MSE}(\bar{z}'^{\textit{avg}}, \bar{p}^i) + \beta \mathcal{L}_{TCR}([z^1, ..., z^N])\ .
\end{equation}
Unlike SimSiam, BYOL-CMP leverages the normalized features encoded by $\theta'$ instead of the ones encoded by $\theta$.

\paragraph{SimCLR-CMP} Unlike the previous methods, it employs a contrastive loss which, for each minibatch $x = \{x_j\}_{j=1}^{B}$, enforces the latent representations of two augmentations of each $x_j$ to be close, while distancing them from those of all other samples in the minibatch.
\begin{align}
\ell_\textit{SimCLR}(z_k^a, z_k^b) &= -\log \frac{\exp(S_C(z_k^a, z_k^b)/\tau)}{\sum_{\tilde{z} \in  \mathbb{N} \cup z_k^b} \exp(S_C(z_k^a, \tilde{z})/\tau)} \\
\mathcal{L}_\textit{SimCLR} &= \frac{1}{2B} \sum_{k=1}^{B} [\ell_\textit{SimCLR}(z_k^1, z_k^2) + \ell_\textit{SimCLR}(z_k^2, z_k^1)] \ ,
\end{align}
where $\mathbb{N} = {\bigcup_{j=1, \ j\neq k}^B \bigcup_{i=1}^N z_j^i}$, i.e. the set of negatives composed of feature views from all other samples.

Similarly as for non-contrastive methods, with SimCLR-CMP we enforce similarity between each view of a sample $z_k^i$ and its average $z_k^\textit{avg}$.
In addition, the contrastive loss introduces negatives, which must be carefully managed in a multi-view setup.
We chose to employ as negatives all the other views from all other samples. The resulting loss reads as follows:

\begin{equation}
\label{eq:simclr-cmp}
\ell_\textit{SimCLR-CMP}(z_k^a, z_k^\textit{avg}) = -\log \frac{\exp(S_C(z_k^a, z_k^\textit{avg})/\tau)}{\sum_{\tilde{z} \in  \mathbb{N} \cup z_k^\textit{avg}} \exp(S_C(z_k^a, \tilde{z})/\tau)}
\end{equation}

\begin{equation}
\mathcal{L}_\textit{SimCLR-CMP} = \frac{1}{B} \sum_{k=1}^{B} \frac{1}{N} \sum_{i=1}^{N} [\ell_\textit{SimCLR-CMP}(z_k^i, z_k^\textit{avg})] +  \beta \mathcal{L}_{TCR}([z^1, ..., z^N])\ ,
\end{equation}

\subsection{CMP with Masked Autoencoders}
\begin{figure}[t]
    \centering
    \includegraphics[width=1\linewidth]{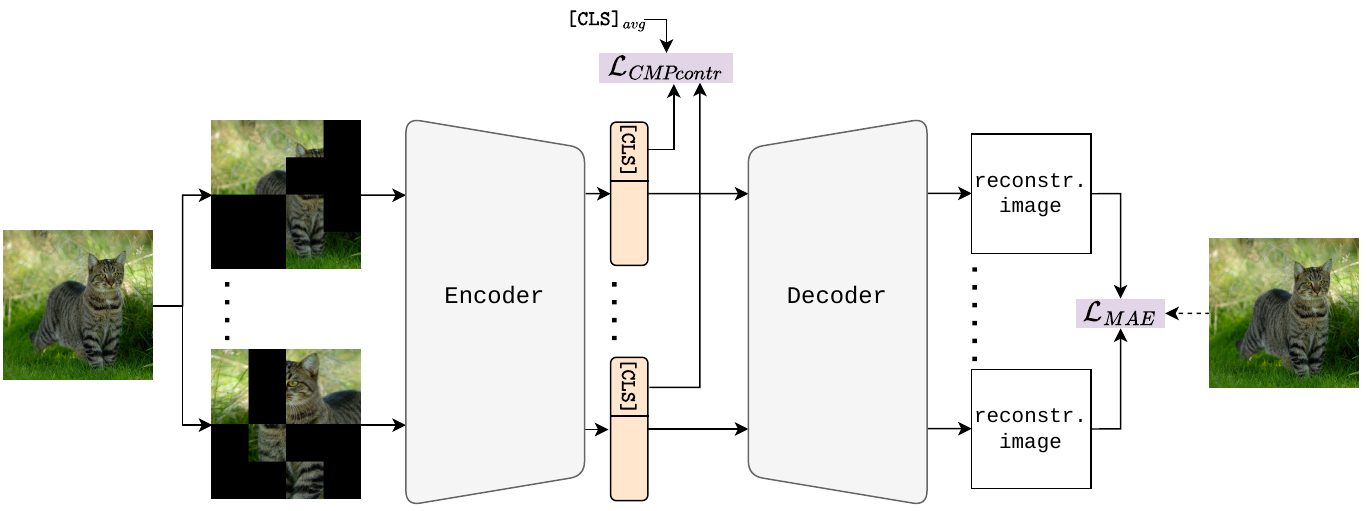}
    \caption{CMP-MAE: differing from conventional MAE, we extract multiple patches from a sample, each paired with a different mask. We calculate the reconstruction loss for each of those and we add a contrastive term on the  encoder \texttt{[CLS]} token to enforce multi-patch relations.}
    \label{fig:cmp-mae}
\end{figure}
CMP is a flexible framework which allows to extend the multipatch paradigm also for SSL method beyond instance discrimination.
We also propose to extend Masked Autoencoders (MAE)~\cite{he2021mae} with CMP for OCSSL.
MAE are SSL models that learn visual representations by reconstructing randomly masked portions of input images.
An input image is first divided into non-overlapping patches of fixed size (e.g., $16 \times 16$ pixels), which are then linearly embedded and augmented with positional encodings. The architecture consists of an asymmetric encoder-decoder design: the encoder $f$ processes only the visible, unmasked patches through a Vision Transformer (ViT), while a lightweight decoder $g$ reconstructs the original image from the latent representation combined with learnable mask tokens inserted at the positions of masked patches. By masking a large proportion of patches (typically 75\%), MAE forces the model to learn rich semantic representations that capture the underlying structure and context of images, rather than memorizing low-level details. The training objective is to minimize the reconstruction error exclusively on the masked patches, formalized as:
\begin{equation}
\mathcal{L}_{\text{MAE}}(x, m) =  \left\|\mathbf{x}[m==1] - g(f(\mathbf{x}[m==0]) , e[m==1] ) \right\|^2
\end{equation}
where $m$ denotes the binary patch mask, $f$ is the encoder, $g$ is the decoder, $e$ are learnable patch embeddings inserted in place of the masked patches after the encoder.

Extending CMP to this kind of architecture introduces two challenges: (1) how to practically extract multiple patches for a model where a single image is needed; (2) how to enforce multipatch relationships in the loss.

We solve (1) by ensuring that a different mask is selected for each augmented view (see  Fig.~\ref{fig:cmp-mae}).
This results in each of the $N$ extracted views having a different set of (e.g. $16 \times 16$) patches, instead of simply being a different crop of the image.
To address (2), we enforce MAE multi-view relations with an additional \emph{instance discrimination} loss, calculated on the \texttt{[CLS]} token of each view after the MAE encoder.
Other studies demonstrated the benefits of introducing contrastive losses in MAE, starting from a pair of augmented views: CAN \cite{mishra2022can} employs a contrastive loss, applied on the average pooling of the unmasked patches; MSA \cite{zhu2024msa} computes a \emph{high-level} contrastive loss between the \texttt{[CLS]} tokens after the decoder and an additional \emph{low-level} contrastive loss between both \texttt{[CLS]} and average patch features after the decoder.
Following these works, we decide to employ additional contrastive and TCR losses on the encoder \texttt{[CLS]} token $z^i$ to enforce multipatch relationships.

In summary, the resulting loss for CMP-MAE reads as follows:
\begin{equation}
    \mathcal{L}_{MAE-CMP} = \frac{1}{N} \sum_{i=1}^{N} \mathcal{L}_{MAE}(x^i,m^i) +\mathcal{L}_{CMPcontr}(z^i, z^\textit{avg}) + \beta\mathcal{L}_{TCR}([z^1, ..., z^N]) \ ,
\end{equation}
where $\mathcal{L}_{CMPcontr}$ is the same as SimCLR-CMP loss (Eq.~\ref{eq:simclr-cmp}) calculated on the entire minibatch , $\mathcal{L}_{CMPcontr}(z^i, z^\textit{avg})=\frac{1}{B} \sum_{k=1}^{B}\ell_\textit{SimCLR-CMP}(z_k^i, z_k^\textit{avg})$.

\section{Experiments}

\begin{figure}[t]
    \centering
    \includegraphics[width=1\linewidth]{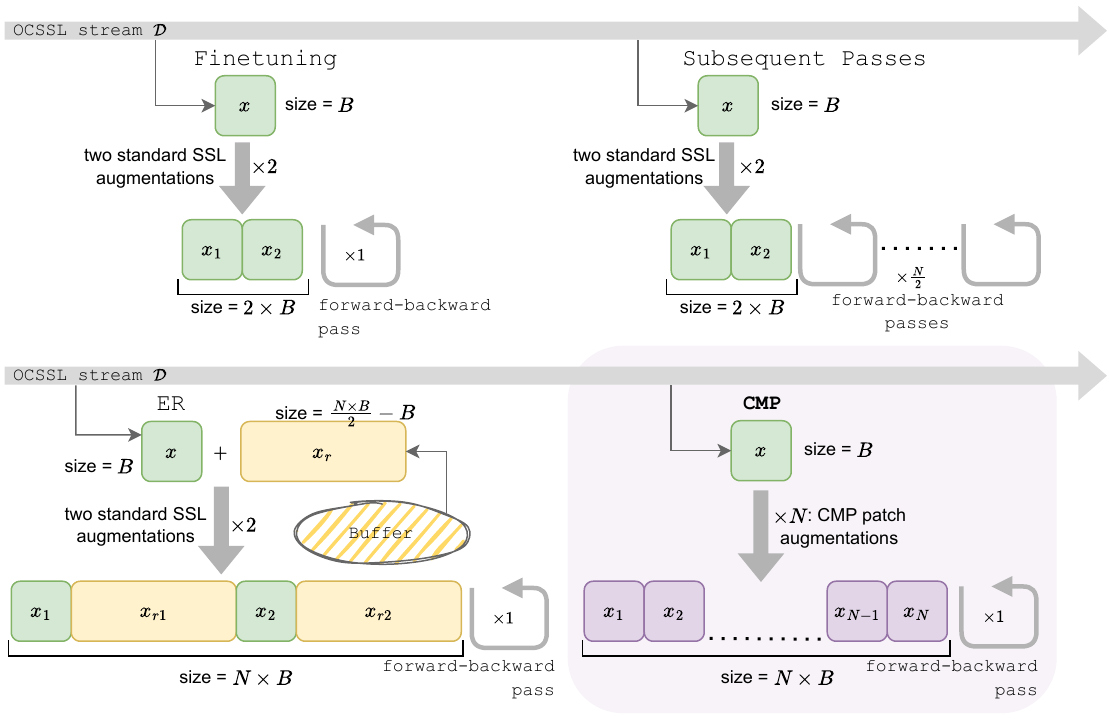}
    \caption{Training minibatch composition for SSL Instance Discrimination methods of naive Finetuning, Subsequent Passes, ER and CMP. Finetuning only employs the stream minibatch, Subsequent Passes runs multiple training steps on the stream minibatch only and ER concatenates it with buffer samples; all of those extract two conventional augmentations for SSL loss. CMP, instead, extracts multiple augmented patches to obtain the same training amount for minibatch.}
    \label{fig:mb_composition}
\end{figure}

\begin{table}[!t]
    \caption{Linear probing accuracy on Split CIFAR-100 and Split ImageNet100. We report results mean and standard deviation across 3 runs. Best in \textbf{bold}.
    \\
    $^\dagger$: CaSSLe requires task boundaries and this violates online assumptions.
    }\label{tab:results-b200}
    \centering
    \small
    \resizebox{!}{0.44\textheight}{
    \begin{tabular}{ccccc}
    \toprule
        \multirow{2}{*}{\textsc{SSL Method}}& \multirow{2}{*}{\textsc{Strategy}} & \multirow{2}{*}{$\mathcal{M}$ \textsc{size}} & \multicolumn{2}{c}{\textsc{Probing Accuracy}} \\
         &  & & CIFAR-100 & ImageNet100 \\
        
        \cmidrule(rl){1-1}\cmidrule(rl){2-2} \cmidrule(rl){3-3} \cmidrule(rl){4-5}
        EMP-SSL & - & $0$ & $28.5 \pm {\scriptstyle 0.6}$ & $32.7 \pm {\scriptstyle 1.1}$ \\
        \midrule
        \multirow{6}{*}{SimSiam}
        & \revise{\textit{i.i.d.}} & $0$ & $26.8 \pm {\scriptstyle 0.3}$ & $34.6 \pm {\scriptstyle 1.1}$ \\
        & \textit{CaSSLe}$^\dagger$ & $0$ & $21.3 \pm {\scriptstyle 1.3}$ & $19.7 \pm {\scriptstyle 0.2}$ \\
        & finetuning & $0$ & $17.9 \pm {\scriptstyle 0.7}$ & $11.7 \pm {\scriptstyle 0.5}$ \\
        & Subsequent Passes & $0$ & $24.9 \pm {\scriptstyle 0.7}$ & $27.9 \pm {\scriptstyle 0.9}$ \\
        & FIFO ER & $90$  & $25.5 \pm {\scriptstyle 0.5}$ & $30.0 \pm {\scriptstyle 1.7}$ \\
        & Reservoir ER & $2000$ & $27.6 \pm {\scriptstyle 0.4}$ & $39.5 \pm {\scriptstyle 0.5}$ \\
        & MinRed &  $2000$&  $30.6 \pm {\scriptstyle 0.3}$ & $39.4 \pm {\scriptstyle 0.4}$ \\
        & CLA-E &  $2000$&  $24.4 \pm {\scriptstyle 0.4}$ & $32.3 \pm {\scriptstyle 0.1}$ \\
        & CLA-R &  $2000$&  $31.4 \pm {\scriptstyle 0.7}$ & $41.1 \pm {\scriptstyle 0.1}$ \\
        & \textbf{CMP} (our) & $0$ & $\mathbf{36.9 \pm {\scriptstyle 0.6}}$ & $\mathbf{42.1 \pm {\scriptstyle 1.5}}$\\
        \midrule
        \multirow{6}{*}{BYOL}
        &\revise{\textit{i.i.d.}} & $0$ & $31.2 \pm {\scriptstyle 0.3}$ & $41.3 \pm {\scriptstyle 0.2}$ \\
        & \textit{CaSSLe}$^\dagger$ & $0$ & $16.4 \pm {\scriptstyle 1.2}$ & $15.3 \pm {\scriptstyle 1.2}$ \\
        & finetuning & $0$ & $13.3 \pm {\scriptstyle 0.0}$ & $11.3 \pm {\scriptstyle 0.2}$ \\
        & Subsequent Passes & $0$ & $24.5 \pm {\scriptstyle 1.0}$ & $28.7 \pm {\scriptstyle 0.6}$ \\
        & FIFO ER  & $90$ & $27.6 \pm {\scriptstyle 0.7}$ & $29.8 \pm {\scriptstyle 0.8}$ \\
        & Reservoir ER &  $2000$&  $32.0 \pm {\scriptstyle 0.1}$ & $40.3 \pm {\scriptstyle 0.7}$ \\
        & MinRed &  $2000$&  $32.4 \pm {\scriptstyle 1.1}$ & $41.5 \pm {\scriptstyle 0.7}$ \\
        & CLA-E &  $2000$&  $30.5 \pm {\scriptstyle 0.2}$ & $39.7 \pm {\scriptstyle 0.3}$ \\
        & CLA-R &  $2000$&  $30.9 \pm {\scriptstyle 0.7}$ & $40.6 \pm {\scriptstyle 0.2}$ \\
        & \textbf{CMP} (our) & $0$ & $\mathbf{40.2 \pm {\scriptstyle 0.6}}$ & $\mathbf{49.3 \pm {\scriptstyle 0.4}}$ \\
        \midrule
        \multirow{7}{*}{SimCLR}
        & \revise{\textit{i.i.d.}} & $0$ & $30.2 \pm {\scriptstyle 0.6}$ & $35.8 \pm {\scriptstyle 0.8}$ \\
        & \textit{CaSSLe}$^\dagger$ & $0$ & $19.9 \pm {\scriptstyle 1.2}$ & $20.8 \pm {\scriptstyle 0.6}$ \\
        & finetuning & $0$ & $18.0 \pm {\scriptstyle 0.1}$ & $20.3 \pm {\scriptstyle 0.2}$ \\
        & Subsequent Passes & $0$ & $28.2 \pm {\scriptstyle 0.6}$ & $30.4 \pm {\scriptstyle 0.5}$ \\
        & FIFO ER  & $90$ & $30.2 \pm {\scriptstyle 0.6}$ & $32.6 \pm {\scriptstyle 1.4}$ \\
        & Reservoir ER &  $2000$&  $34.8 \pm {\scriptstyle 0.4}$ & $37.3 \pm {\scriptstyle 0.4}$ \\
        & MinRed &  $2000$&  $ 35.1 \pm {\scriptstyle 0.3}$ & $36.2 \pm {\scriptstyle 1.0}$ \\
        & SCALE &  $2000$&  $23.7 \pm {\scriptstyle 0.5}$ & $23.1 \pm {\scriptstyle 0.4}$ \\
        & CLA-E &  $2000$&  $33.9 \pm {\scriptstyle 0.4}$ & $40.4 \pm {\scriptstyle 0.1}$ \\
        & CLA-R &  $2000$&  $35.1 \pm {\scriptstyle 0.2}$ & $40.9 \pm {\scriptstyle 0.4}$ \\
        & \textbf{CMP} (our) & $0$ & $\mathbf{41.1 \pm {\scriptstyle 0.2}}$ & $\mathbf{48.0 \pm {\scriptstyle 1.1}}$ \\
    \bottomrule
\end{tabular}
}
\end{table}



We conducted experiments on two OCSSL class-incremental streams: Split CIFAR-100 and Split ImageNet100, with 20 splits each. We set the streaming minibatch size $B$ to 10 (i.e., number of examples available at each training iteration), and, for each, CMP extracts $N=20$ patches, resulting in a final batch size of $200$ (see Figure~\ref{fig:mb_composition}).
\revise{We treat $N$ as an environmental variable of the OCSSL scenario, indicating the maximum allowable compute per incoming stream batch; setting $N=20$ allows us to align with the minibatch size used in other OCSSL papers~\citep{cignoni2025cla, yu2023scale, purushwalkam2022minred}.}
More details \revise{and ablation} on augmentations and patch protocols in~\ref{sec:augmentations}.
For CMP, we set $\epsilon=0.2$ and $\beta=0.01$ for $\mathcal{L}_\textit{TCR}$ (ablation follows \revise{in Sec.~\ref{sec:beta_ablation}}).
\revise{We selected $\beta$ after a coarse grid search on a validation set comprising 10\% of the data, exploring the same values as in Section~\ref{sec:beta_ablation}. }
We chose standard ResNet-18 as the backbone network, optimized using SGD with $0.9$ momentum and $10^{-4}$ weight decay.
We employed the same learning rate of 0.1 for all methods, except for Subsequent Passes, which required learning rate of $0.01$ due to the higher number of training steps.
After training on the data stream, evaluation was performed via linear probing, as commonly done in SSL. The probe was trained with SGD with decaying learning rate, which reduces by one third whenever the validation accuracy stops improving. Training stopped after 100 epochs or when the learning rate decreased below $1\mathrm{e}{-4}$.

\subsection{Baselines} We compare CMP with both replay and replay-free strategies.
Replay strategies include naive Experience Replay (ER)~\cite{chaudhry2019er_online} and existing OCSSL strategies: MinRed~\cite{purushwalkam2022minred}--which employs a custom buffer that keeps most decorrelated samples, SCALE~\cite{yu2023scale}--which employs a modified SimCLR loss with a regularization component, CLA-E and CLA-R~\cite{cignoni2025cla}--which enforce latent alignment with past features paired with a FIFO buffer.
All replay methods extend the streaming batch size with $90$ replay samples, resulting in $100$ unique samples and a final batch size of $200$ after the conventional two augmentations for each sample in SSL (see Figure~\ref{fig:mb_composition}).
We test naive ER with either a buffer filled with reservoir sampling (memory size 2000) or a small FIFO buffer, which contains only the last $90$ streaming examples (updated with FIFO policy).
FIFO ER results in replaying each time exclusively the most recent samples, thus comparing CMP with an ER strategy with minimal past bias.

For the replay-free strategies, we compare CMP with naive finetuning and \emph{Subsequent Passes} naive strategy, which consists in iterating training on the same streaming minibatch--a common approach in Online CL~\cite{zhang2022rar, soutifcormerais2023comprehensive}-- for $\frac{N}{2}$ times, equaling the number of backward passes as ER and CMP methods (see Figure~\ref{fig:mb_composition}). We also include EMP-SSL~\cite{tong2023emp} and CaSSLe~\cite{fini2022cassle} among the compared methods.
CaSSLe should not be applicable in OCSSL as it requires task boundaries which are not available online, but, for comparison purposes, we still provide this information to the model in our experiments.

\revise{Finally, we compare against an i.i.d. baseline trained offline for multiple epochs, using a minibatch size of $100$, resulting in the same $200$ views after conventional two augmentations.
Following the methodology of~\cite{cignoni2025cla}, which provides a simple way to derive an equal-compute i.i.d. baseline for OCSSL methods, we train this baseline for 10 epochs in our setting.
}


\section{Results} 
In Tab. \ref{tab:results-b200}, we report the linear probing accuracy computed at the end of training on all the stream.
CMP surpasses all ER-based methods.
This is surprising, as ER is often considered the best-performing method in online CL~\cite{soutifcormerais2023comprehensive}, if not even a requirement needed to mitigate the small amount of streaming examples available at each step.
In particular, BYOL-CMP is the best-performing method on ImageNet100, while SimCLR performs the best in CIFAR100.
This clarifies and explains the advantage of CMP compared to EMP, since CMP is able to combine the benefits of respectively the EMA-updated encoder from BYOL and the contrastive loss from SimCLR with the multiple views per minibatch of CMP.
A similar protocol could improve the performance of other SSL methods as well.
Our hypothesis that increasing the minibatch size at each training step is crucial for the final performance is validated by CMP, which achieves more than double the accuracy of simple fine-tuning (where the minibatch is not extended).
Constraints on buffer availability hinder performance, confirming that CMP enhances fast adaptation in OCSSL scenarios.

Among the baselines, both MinRed and ER with Reservoir sampling achieve high performance, due to both maintaining an unbiased subset of past samples from the stream in their memory buffer.
In contrast, plain FIFO and Subsequent Passes obtain similar results.
Although both methods effectively increase the computational budget per step--FIFO by enlarging the minibatch with the most recent samples and Subsequent Passes by performing multiple backward updates on the same minibatch--the lack of access to a diverse set of past data ultimately limits their performance.
CLA-E and CLA-R, instead, achieve competitive results even though they employ a FIFO buffer, due to the advantage imposed by the additional latent alignment.

While CaSSLe achieves excellent results in offline continual SSL, where the learner typically trains for hundreds of epochs~\cite{fini2022cassle}, in the challenging OCSSL setting, its replay-free design limits rapid adaptation, resulting in only marginal improvement over naive fine-tuning and highlighting the necessity of replay or increased computation per minibatch.
SCALE, although explicitly designed for OCSSL and taking advantage of a large buffer, performs poorly.

\revise{Interestingly, the i.i.d. baseline performs poorly compared to the best-performing methods: it is clearly outperformed by CMP and, in most settings, by Reservoir ER.
This counterintuitive result is consistent with~\cite{cignoni2025cla}, which attributes it to two factors.
First, forgetting plays a reduced role in OCSSL, which also explains why replay-free strategies such as CMP can perform well.
Second, OCSSL rewards fast adaptation under a limited computational budget, whereas an i.i.d. model trained for multiple epochs over the whole dataset converges more slowly.
For example, Reservoir ER concentrates training on a smaller subset of the data, so each sample receives more training iterations, which is advantageous under a fixed compute budget.
This effect is even stronger for CMP, whose multi-patch formulation is explicitly designed to promote fast adaptation.}

Overall, we find CMP to be an effective solution for OCSSL scenarios, offering a competitive replay-free approach that is competitive or superior with respect to existing replay-based OCSSL approaches, even the ones also leveraging multiple patches like EMP-SSL.

\subsection{Architectural Ablation}
\begin{table}[t]
    \caption{Architectural Ablation of CMP components and training strategy.}
    \label{tab:archtectural_ablation}
    \centering
    \resizebox{\textwidth}{!}{%
    \begin{tabular}{ccccccc}
        \toprule
        & & Replay & MultiPatches & $\mathcal{L}_{\textit{CMP}}$
        & CIFAR-100 & ImageNet100 \\
        \cmidrule(rl){2-2}
        \cmidrule(rl){3-5}
        \cmidrule(rl){6-7}

        \multirow{5}{*}{\rotatebox[origin=c]{90}{SimSiam}}
        & Subsequent Passes
        & \ding{55} & \ding{55} & \ding{55}
        & $24.9 \pm {\scriptstyle 0.7}$ & $27.9 \pm {\scriptstyle 0.9}$ \\
        & Reservoir ER
        & \ding{51} & \ding{55} & \ding{55}
        & $27.6 \pm {\scriptstyle 0.4}$ & $39.5 \pm {\scriptstyle 0.5}$ \\
        & MultiPatches + pair loss
        & \ding{55} & \ding{51} & \ding{55}
        & $9.6 \pm {\scriptstyle 1.2}$ & $8.4 \pm {\scriptstyle 1.5}$ \\
        & CMP--Replay Only
        & \ding{51} & \ding{51} & \ding{51}
        & $27.1 \pm {\scriptstyle 0.7}$ & $31.0 \pm {\scriptstyle 0.4}$ \\
         & \revise{CMP--Replay Hybrid}
        & \ding{51} & \ding{51} & \ding{51}
        & $34.3 \pm {\scriptstyle 3.1}$ & $\mathbf{42.4 \pm {\scriptstyle 1.2}}$ \\
        & \textbf{CMP (Ours)}
        & \ding{55} & \ding{51} & \ding{51}
        & $\mathbf{36.9 \pm {\scriptstyle 0.6}}$ & $\mathbf{42.1 \pm {\scriptstyle 1.5}}$ \\

        \midrule

        \multirow{5}{*}{\rotatebox[origin=c]{90}{BYOL}}
        & Subsequent Passes
        & \ding{55} & \ding{55} & \ding{55}
        & $24.5 \pm {\scriptstyle 1.0}$ & $28.7 \pm {\scriptstyle 0.6}$ \\
        & Reservoir ER
        & \ding{51} & \ding{55} & \ding{55}
        & $32.0 \pm {\scriptstyle 0.1}$ & $40.3 \pm {\scriptstyle 0.7}$ \\
        & MultiPatches + pair loss
        & \ding{55} & \ding{51} & \ding{55}
        & $18.5 \pm {\scriptstyle 0.1}$ & $27.5 \pm {\scriptstyle 1.3}$ \\
        & CMP--Replay Only
        & \ding{51} & \ding{51} & \ding{51}
        & $31.6 \pm {\scriptstyle 0.2}$ & $40.7 \pm {\scriptstyle 0.3}$ \\
         & \revise{CMP--Replay Hybrid}
        & \ding{51} & \ding{51} & \ding{51}
        & $37.8 \pm {\scriptstyle 2.4}$ & $43.9 \pm {\scriptstyle 1.1}$ \\
        & \textbf{CMP (Ours)}
        & \ding{55} & \ding{51} & \ding{51}
        & $\mathbf{40.2 \pm {\scriptstyle 0.6}}$ & $\mathbf{49.3 \pm {\scriptstyle 0.4}}$ \\

        \midrule

        \multirow{5}{*}{\rotatebox[origin=c]{90}{SimCLR}}
        & Subsequent Passes
        & \ding{55} & \ding{55} & \ding{55}
        & $28.2 \pm {\scriptstyle 0.6}$ & $30.4 \pm {\scriptstyle 0.5}$ \\
        & Reservoir ER
        & \ding{51} & \ding{55} & \ding{55}
        & $34.8 \pm {\scriptstyle 0.4}$ & $37.3 \pm {\scriptstyle 0.4}$ \\
        & MultiPatches + pair loss
        & \ding{55} & \ding{51} & \ding{55}
        & $ 29.8 \pm {\scriptstyle 0.5}$ & $36.1 \pm {\scriptstyle 0.2}$ \\
        & CMP--Replay Only
        & \ding{51} & \ding{51} & \ding{51}
        & $32.4 \pm {\scriptstyle 0.5}$ & $37.1 \pm {\scriptstyle 1.1}$ \\
        & \revise{CMP--Replay Hybrid}
        & \ding{51} & \ding{51} & \ding{51}
        & $39.7 \pm {\scriptstyle 0.2}$ & $41.4 \pm {\scriptstyle 0.6}$ \\
        & \textbf{CMP (Ours)}
        & \ding{55} & \ding{51} & \ding{51}
        & $\mathbf{41.1 \pm {\scriptstyle 0.2}}$ & $\mathbf{48.0 \pm {\scriptstyle 1.1}}$ \\

        \bottomrule
    \end{tabular}%
    }
\end{table}
Table~\ref{tab:archtectural_ablation} examines three architectural and training choices underlying CMP: the use of \emph{replay}, the extraction of $N=20$ patches rather than the conventional two augmented views (\emph{MultiPatches}), and the proposed loss formulation, $\mathcal{L}_{\textit{CMP}}$. All variants use the same number of per-sample backward passes for each stream batch, following the protocol illustrated in Fig.~\ref{fig:mb_composition} and used in the main experiments.

Consistent with our earlier analysis, \emph{Subsequent Passes} underperforms \emph{Reservoir ER}, supporting the benefit of incorporating replay samples.
To assess whether extracting additional patches alone improves performance, we evaluate \emph{MultiPatches + pair loss}, which partitions the $N$ patches into $N/2$ pairs and applies the standard paired SSL loss to each.
This variant performs particularly poorly with SimSiam and falls below other replay-based baselines with BYOL and SimCLR. These results suggest that increasing the number of patches alone is insufficient and highlight the importance of a loss formulation that effectively exploits their diversity.
\emph{CMP--Replay Only}, which applies CMP exclusively to samples drawn from the replay buffer, underperforms standard CMP.
One possible explanation is that the finite replay buffer offers less sample diversity than the full stream, whereas standard CMP exploits incoming stream samples.
\revise{\emph{CMP--Replay Hybrid} concatenates buffer and stream samples before multipatch augmentation, adding 10 replay samples to the 10 stream samples and extracting N=10 patches instead of N=20 to mantain equal compute.
This varian recovers most of the gap left by \emph{CMP--Replay Only} and clearly outperforms Reservoir ER, but it does not outperform standard CMP.
On CIFAR-100, it is slightly below CMP for all three SSL methods, with the SimSiam gap within the run-to-run variability.
On ImageNet100, it is on par with CMP for SimSiam, but falls clearly behind for BYOL and SimCLR.
These results confirm that the benefit of CMP comes from applying the multipatch formulation to the incoming stream, and that adding replayed samples does not provide further gains, while introducing a memory buffer and the privacy constraints that come with it.}

\revise{Finally, \ref{sec:tcr-replay} ablates the impact of applying CMP's TCR Loss to conventional Replay.}

\subsection{Ablation of $\beta$ Hyperparameter}
\label{sec:beta_ablation}
\begin{figure}[t]
    \centering
    \includegraphics[width=1\linewidth]{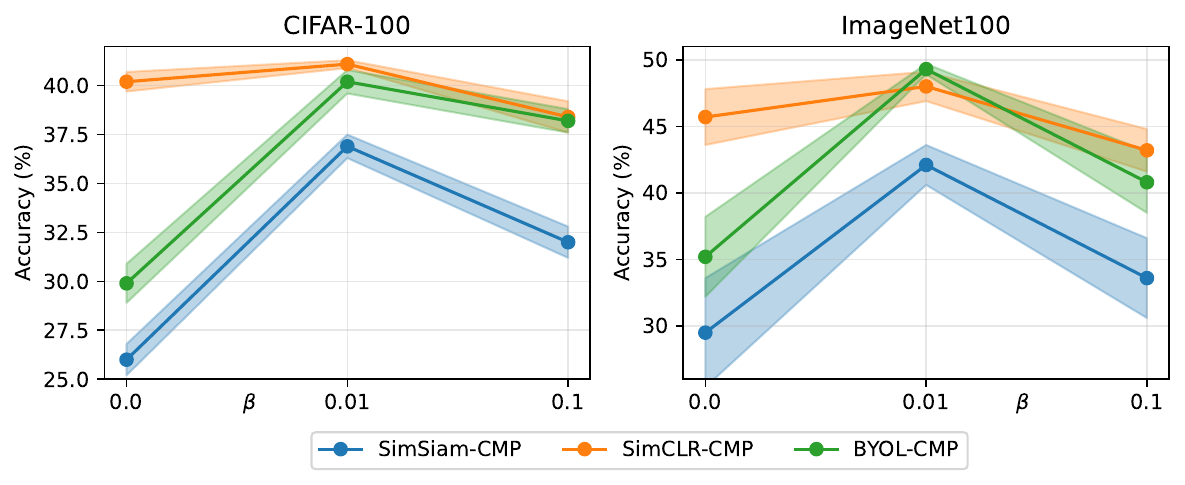}
    \caption{
    Ablation of $\beta$ hyperparameter regulating the strength of the additional TCR loss, on both CIFAR-100 (left) and Imagenet100 (right). We report mean and standard deviation over 3 runs.
    }
    \label{fig:tcr_ablation}
\end{figure}
Figure~\ref{fig:tcr_ablation} presents an ablation study on the coefficient $\beta$, which controls the strength of the additional TCR loss in CMP formulation.
We report linear probing accuracy for SimSiam, SimCLR, and BYOL on both CIFAR-100 and ImageNet-100.
Across all settings, a small value of $\beta=0.01$ consistently yields the best overall performance.
In contrast, removing the TCR loss entirely ($\beta=0.0$) results in the worst outcomes for SimSiam and BYOL, highlighting the importance of this regularization term.
However, for SimCLR, the impact of TCR loss is more limited, with performance varying only marginally as $\beta$ changes and results with $\beta=0.0$ remaining competitive.
This behavior is consistent with the inherently contrastive nature of the SimCLR objective, which already provides a strong mechanism for preventing representational collapse~\cite{chen2020simsiam}, thereby reducing reliance on the additional TCR loss. Nevertheless, incorporating TCR still provides measurable improvements for SimCLR in the multi-patch setting.

\subsection{$N$ Ablation}
\begin{figure}[t]
    \centering
    \includegraphics[width=1\linewidth]{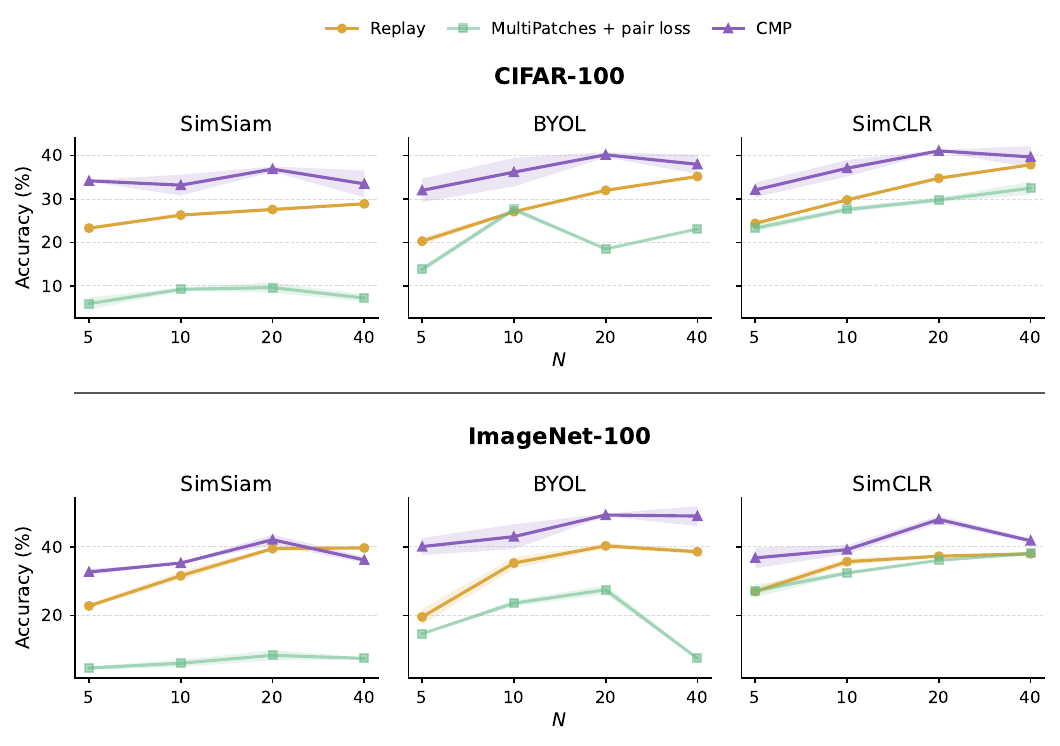}
    \caption{
    Ablation of $N$, the number of extracted patches per batch sample. We report mean and standard deviation over 3 runs.
    }
    \label{fig:n_ablation}
\end{figure}
Figure~\ref{fig:n_ablation} presents results for varying number of $N$, i.e. the number of extracted patches from each sample in the incoming batch. We compare CMP against ER with Reservoir and the \emph{MultiPatches + pair loss} baseline.
For ER, we extract only 2 augmentation for each sample but extract additional replay samples from the buffer as shown in Figure~\ref{fig:mb_composition}, as we did for the main experiments. \emph{MultiPatches + pair loss}, instead, employs the same patches as CMP.

CMP consistently outperforms \emph{MultiPatches + pair loss}, indicating that its gains cannot be attributed solely to extracting more patches. CMP also surpasses ER in nearly all settings, with the sole exception of SimSiam on ImageNet-100 at $N=40$. These results suggest that a moderate number of patches is sufficient to benefit from CMP. 
However, ER generally improves as $N$ increases, while CMP tends to saturate, achieving its highest accuracy at $N=20$ across most SSL backbones and datasets.
This is easily explained by the limited diversity of patches extracted from the same samples: as their number grows, some patches become increasingly similar, introducing redundancy within the batch.
In contrast, ER retrieves additional samples from the replay buffer, increasing sample diversity without the same constraint.

\subsection{Experiments on CMP-MAE}
\label{sec:experiments_cmp_mae}
\begin{table}[t]
     \caption{MAE and CMP experiments. Linear probing accuracy on Split ImageNet100 and CLEAR100. We report results mean and standard deviation across 3 runs. Best in \textbf{bold}.}
    \label{tab:results-mae}
    \centering
    \small
    \begin{tabular}{cccc}
    \toprule
        \multirow{2}{*}{\textsc{Strategy}} & \multirow{2}{*}{$\mathcal{M}$ \textsc{size}} & \multicolumn{2}{c}{\textsc{Probing Accuracy}} \\
         & & ImageNet100 & CLEAR100 \\
         \cmidrule(rl){1-2}\cmidrule(rl){3-3} \cmidrule(rl){4-4}
        finetuning & $0$ & $11.2 \pm {\scriptstyle 1.4}$ & $15.3 \pm {\scriptstyle 0.5}$ \\
        Subsequent Passes & $0$ & $14.8 \pm {\scriptstyle 0.6}$ & $16.8 \pm {\scriptstyle 2.8}$ \\
        FIFO ER  & $90$ & $13.9 \pm {\scriptstyle 1.1}$ & $18.0 \pm {\scriptstyle 0.4}$ \\
        Reservoir ER &  $2000$&  $13.0 \pm {\scriptstyle 2.9}$ & $18.6 \pm {\scriptstyle 0.2}$ \\
        MinRed  & $2000$ & $12.9 \pm {\scriptstyle 0.2}$ & $16.0 \pm {\scriptstyle 0.3}$ \\
        \textbf{CMP-MAE} w/o $\mathcal{L}_\textit{CMPcontr}$ & $0$ & $20.8 \pm {\scriptstyle 0.6}$ & $21.4 \pm {\scriptstyle 0.4}$ \\
        \textbf{CMP-MAE} & $0$ & $\mathbf{23.1 \pm {\scriptstyle 0.5}}$ & $\mathbf{32.8 \pm {\scriptstyle 0.6}}$ \\
    \bottomrule
\end{tabular}
\end{table}

Table~\ref{tab:results-mae} reports linear probing accuracy for CMP-MAE and competing MAE-based baselines. We follow the same experimental protocol as in the previous experiments, with two differences: we adopt a ViT-Tiny~\cite{dosovitskiy2021vit} backbone and use MAE as the underlying self-supervised method, replacing the ResNet-18 architecture and instance-discrimination objectives. In addition, we evaluate on CLEAR100~\cite{lin2021clear}, a domain-incremental benchmark in which images exhibit a smooth temporal evolution across 10 tasks.
\revise{\ref{sec:cmp_vit} analyzes results with a ViT-Tiny backbone but with a SimCLR objective instead.}

CMP consistently outperforms all baselines on both ImageNet-100 and CLEAR100. In this setting, replay-based strategies are less effective: Minred, ER Reservoir and FIFO perform only marginally better than simple fine-tuning and, on ImageNet-100, are even outperformed by Subsequent Passes.

Removing the contrastive loss from CMP reduces performance -- especially for CLEAR100 -- but still maintains a clear advantage over all baselines. This result highlights the contribution of $\mathcal{L}_{\textit{contr}}$, which enables CMP-MAE to better exploit the variability induced by multiple patches ($N$), leading to stronger representations.

\subsection{Computational Cost}
\begin{table*}[t]
    \caption{Computational cost of training on CIFAR-100.
    We report total training time in seconds,
    total training operations expressed in TFLOPs, peak GPU memory usage in GB.}
    \label{tab:tr-times}
    \centering
    \small
    \setlength{\tabcolsep}{4pt}
    \resizebox{\textwidth}{!}{
    \begin{tabular}{*{10}{c}}
        \toprule
        & \multicolumn{3}{c}{SimSiam}
        & \multicolumn{3}{c}{BYOL}
        & \multicolumn{3}{c}{SimCLR} \\
        \cmidrule(lr){2-4}
        \cmidrule(lr){5-7}
        \cmidrule(lr){8-10}
        Strategy
        & Time & TFLOPs & Peak mem.
        & Time & TFLOPs & Peak mem.
        & Time & TFLOPs & Peak mem. \\
        & (s) & & (GB)
        & (s) & & (GB)
        & (s) & & (GB) \\
        \midrule
        Finetuning
        & 161  & 301.6 & 0.30 & 158  & 401.8 & 0.35 & 188  & 300.5 & 0.28 \\
        Subseq. Passes
        & 1506 &  3015.9 & 0.34 & 1761 & 4018.5 & 0.39 & 1484 & 3004.8 & 0.31 \\
        FIFO ER
        & 1036 & 3010.5 & 1.16 & 1096 & 4011.3 & 1.21 & 1045 & 3001.4 & 1.13 \\
        Reservoir ER
        & 1052 & 3010.5 & 1.19 & 1092 & 4011.3 & 1.24 & 1045 & 3001.4 & 1.17 \\
        MinRed
        & 1037 & 3463.3 & 1.09 & 1024 & 4364.9 & 1.13 & 1039 & 3455.0 & 1.06 \\
        SCALE
        & --   & --  & --  & --   & --  & --  & 1238 & -- & -- \\
        CMP
        & 964  & 3038.5 & 1.73 & 994  & 4041.1 & 1.80 & 959  & 3029.5 & 1.71 \\
        \bottomrule
    \end{tabular}
    }
\end{table*}
Table~\ref{tab:tr-times} reports the training time, total FLOPs, and peak GPU memory usage on CIFAR-100 for all strategies using the evaluated SSL backbones.
All experiments were run on a single NVIDIA A100 GPU with 64 GB of memory.
Replay-based methods (including MinRed) exhibit comparable training times, while CMP is slightly faster, likely due to the removal of buffer management overhead.
CMP also requires a similar number of FLOPs to FIFO and Reservoir ER, with less than 1\% overhead, and fewer FLOPs than MinRed. However, its peak GPU memory usage is higher (1.71--1.80 GB versus 1.06--1.24 GB for these replay-based methods), indicating that removing replay does not necessarily reduce peak training memory.
In contrast, SCALE is moderately slower than other replay approaches, presumably due to the additional regularization term, which requires an extra forward pass through the frozen model from the previous step~\cite{yu2023scale}.
As expected, naive fine-tuning achieves the shortest training time, lowest FLOPs, and lowest peak memory usage, but at the cost of substantially reduced overall training and inferior performance.
Finally, Subsequent Passes is comparatively the slowest method, despite performing the same number of backward passes as ER-based methods and CMP.
Its FLOPs are nevertheless comparable to those of FIFO ER, Reservoir ER, and CMP, while its peak memory usage remains close to that of fine-tuning.

\section{Conclusion}
In this work, we introduced CMP, a novel framework designed for learning representations in the OCSSL scenario, which is characterized by an online continual data stream, where no information about data drift is available and where only a few unlabeled examples can be accessed at a time.
By extracting and relating multiple augmented patches from a single example, CMP effectively captures higher-order structural dependencies through an N-ary relationship in a shared feature space that are able to improve convergence.

Our extensive evaluation demonstrates that not only can CMP learn effective representations online, but it also surpasses both replay-based and replay-free baselines in challenging OCSSL scenarios.
Crucially, despite achieving significantly higher performance, CMP maintains similar training times to standard methods, as the N-ary relationships are approximated efficiently without the need for exhaustive pairwise comparisons or the storage and computational overhead associated with an external replay buffer, which is commonly considered an essential component of Online CL.
We further prove the soundness of CMP by proving its effectiveness across both class-incremental and domain-incremental benchmarks, and across different families of SSL methods, as it performs well both with instance discrimination methods and MAE.



\subsection{Limitations and Future Works}
While this study provides a solid basis for extending the CMP framework to diverse SSL paradigms—including instance discrimination methods like SimCLR and masked reconstruction models like MAE—there remain several avenues for further exploration. Future research could investigate the integration of CMP with other popular SSL architectures, such as contrastive MoCo~\cite{he2020moco} or alternative reconstruction-based models like BeiT~\cite{bao2022beit}.
Furthermore, it would be valuable to evaluate CMP's performance with less common classes of SSL methods, such as augmentation prediction (e.g., RotNet~\cite{gidaris2018rotnet}). Expanding the CMP framework to these varied objectives will further validate its versatility and robustness as a general-purpose, \emph{memory-and-replay-free} solution for online continual learning.

Moreover, in this work, we focus exclusively on the OCSSL setting and do not investigate the offline continual SSL scenario. Nevertheless, the proposed multi-patch formulation may provide additional, currently unexplored benefits in offline regimes as well, which we leave for future work.

Furthermore, our results demonstrate that an encoder can be trained online in a \emph{memory-and-replay-free} manner. As a natural next step, we plan to extend this framework to the supervised and semi-supervised settings, where fully online, replay-free training from scratch remains largely underexplored in continual learning.


\section*{Funding}
This work was partially supported by the European Union’s Horizon 2020 research and innovation programme under Grant Agreement No. 101168559 (CoEvolution project), and by the Spanish Ministry of Science and Innovation (MCIN/AEI/10.13039/501100011033) and the European Regional Development Fund (FEDER) under project PID2022-143257NB-I00.
We acknowledge Grant AIA2025-163919-C52 funded by MICIU/AEI/ 10.13039 / 501100011033.
We acknowledge ISCRA for awarding this project access to the LEONARDO supercomputer, owned by the EuroHPC Joint Undertaking, hosted by CINECA (Italy) .


\bibliographystyle{elsarticle-num-names} 
\bibliography{mybib}

@article{kirkpatrick2017ewc,
  title={Overcoming catastrophic forgetting in neural networks},
  author={Kirkpatrick, James and Pascanu, Razvan and Rabinowitz, Neil and Veness, Joel and Desjardins, Guillaume and Rusu, Andrei A and Milan, Kieran and Quan, John and Ramalho, Tiago and Grabska-Barwinska, Agnieszka and others},
  journal={Proceedings of the national academy of sciences},
  volume={114},
  number={13},
  pages={3521--3526},
  year={2017},
  publisher={National Academy of Sciences}
}

@incollection{MCCLOSKEY1989109,
  title={Catastrophic interference in connectionist networks: The sequential learning problem},
  author={McCloskey, Michael and Cohen, Neal J},
  booktitle={Psychology of learning and motivation},
  volume={24},
  pages={109--165},
  year={1989},
  publisher={Elsevier}
}

@article{parisi2019continual,
  title={Continual lifelong learning with neural networks: A review},
  author={Parisi, German I and Kemker, Ronald and Part, Jose L and Kanan, Christopher and Wermter, Stefan},
  journal={Neural networks},
  volume={113},
  pages={54--71},
  year={2019},
  publisher={Elsevier}
}

@article{hadsell2020embracing,
 author = {Hadsell, Raia and Rao, Dushyant and Rusu, Andrei A and Pascanu, Razvan},
 journal = {Trends in cognitive sciences},
 number = {12},
 pages = {1028--1040},
 publisher = {Elsevier},
 title = {Embracing change: Continual learning in deep neural networks},
 volume = {24},
 year = {2020}
}

@article{vandeven2019scenarios,
  title={Three scenarios for continual learning},
  author={Van de Ven, Gido M and Tolias, Andreas S},
  journal={arXiv preprint arXiv:1904.07734},
  year={2019}
}

@inproceedings{wei2023onpro,
  title={Online prototype learning for online continual learning},
  author={Wei, Yujie and Ye, Jiaxin and Huang, Zhizhong and Zhang, Junping and Shan, Hongming},
  booktitle={Proceedings of the IEEE/CVF international conference on computer vision},
  pages={18764--18774},
  year={2023}
}

@inproceedings{he2024dyson,
  title={Dyson: Dynamic feature space self-organization for online task-free class incremental learning},
  author={He, Yuhang and Chen, Yingjie and Jin, Yuhan and Dong, Songlin and Wei, Xing and Gong, Yihong},
  booktitle={2024 IEEE/CVF Conference on Computer Vision and Pattern Recognition (CVPR)},
  pages={23741--23751},
  year={2024},
  organization={IEEE}
}

@inproceedings{
urettini2025online,
title={Online Curvature-Aware Replay: Leveraging 2nd Order Information for Online Continual Learning},
author={Edoardo Urettini and Antonio Carta},
booktitle={Forty-second International Conference on Machine Learning},
year={2025},
url={https://openreview.net/forum?id=ek5a5WC4TW}
}

@article{wang2023comprehensive,
  title={A comprehensive survey of continual learning: Theory, method and application},
  author={Wang, Liyuan and Zhang, Xingxing and Su, Hang and Zhu, Jun},
  journal={IEEE transactions on pattern analysis and machine intelligence},
  volume={46},
  number={8},
  pages={5362--5383},
  year={2024},
  publisher={IEEE}
}

@article{mai2021onlinesurv,
  title={Online continual learning in image classification: An empirical survey},
  author={Mai, Zheda and Li, Ruiwen and Jeong, Jihwan and Quispe, David and Kim, Hyunwoo and Sanner, Scott},
  journal={Neurocomputing},
  volume={469},
  pages={28--51},
  year={2022},
  publisher={Elsevier}
}

@article{gui2023sslsurvey,
  title={A survey on self-supervised learning: Algorithms, applications, and future trends},
  author={Gui, Jie and Chen, Tuo and Zhang, Jing and Cao, Qiong and Sun, Zhenan and Luo, Hao and Tao, Dacheng},
  journal={IEEE Transactions on Pattern Analysis and Machine Intelligence},
  volume={46},
  number={12},
  pages={9052--9071},
  year={2024},
  publisher={IEEE}
}

@article{jing2020selfsupervised,
  title={Self-supervised visual feature learning with deep neural networks: A survey},
  author={Jing, Longlong and Tian, Yingli},
  journal={IEEE transactions on pattern analysis and machine intelligence},
  volume={43},
  number={11},
  pages={4037--4058},
  year={2020},
  publisher={IEEE}
}

@inproceedings{gidaris2018rotnet,
 author = {Spyros Gidaris and
Praveer Singh and
Nikos Komodakis},
 bibsource = {dblp computer science bibliography, https://dblp.org},
 booktitle = {6th International Conference on Learning Representations, {ICLR} 2018,
Vancouver, BC, Canada, April 30 - May 3, 2018, Conference Track Proceedings},
 publisher = {OpenReview.net},
 title = {Unsupervised Representation Learning by Predicting Image Rotations},
 url = {https://openreview.net/forum?id=S1v4N2l0-},
 year = {2018}
}

@inproceedings{he2021mae,
 author = {Kaiming He and
Xinlei Chen and
Saining Xie and
Yanghao Li and
Piotr Doll{\'{a}}r and
Ross B. Girshick},
 bibsource = {dblp computer science bibliography, https://dblp.org},
 booktitle = {{IEEE/CVF} Conference on Computer Vision and Pattern Recognition,
{CVPR} 2022, New Orleans, LA, USA, June 18-24, 2022},
 doi = {10.1109/CVPR52688.2022.01553},
 pages = {15979--15988},
 publisher = {{IEEE}},
 title = {Masked Autoencoders Are Scalable Vision Learners},
 url = {https://doi.org/10.1109/CVPR52688.2022.01553},
 year = {2022}
}

@inproceedings{bao2022beit,
 author = {Hangbo Bao and
Li Dong and
Songhao Piao and
Furu Wei},
 bibsource = {dblp computer science bibliography, https://dblp.org},
 booktitle = {The Tenth International Conference on Learning Representations, {ICLR}
2022, Virtual Event, April 25-29, 2022},
 publisher = {OpenReview.net},
 title = {BEiT: {BERT} Pre-Training of Image Transformers},
 url = {https://openreview.net/forum?id=p-BhZSz59o4},
 year = {2022}
}

@inproceedings{chen2020simsiam,
 author = {Xinlei Chen and
Kaiming He},
 bibsource = {dblp computer science bibliography, https://dblp.org},
 booktitle = {{IEEE} Conference on Computer Vision and Pattern Recognition, {CVPR}
2021, virtual, June 19-25, 2021},
 doi = {10.1109/CVPR46437.2021.01549},
 pages = {15750--15758},
 publisher = {Computer Vision Foundation / {IEEE}},
 title = {Exploring Simple Siamese Representation Learning},
 url = {https://openaccess.thecvf.com/content/CVPR2021/html/Chen\_Exploring\_Simple\_Siamese\_Representation\_Learning\_CVPR\_2021\_paper.html},
 year = {2021}
}

@inproceedings{bardes2022vicreg,
 author = {Adrien Bardes and
Jean Ponce and
Yann LeCun},
 bibsource = {dblp computer science bibliography, https://dblp.org},
 booktitle = {The Tenth International Conference on Learning Representations, {ICLR}
2022, Virtual Event, April 25-29, 2022},
 publisher = {OpenReview.net},
 title = {VICReg: Variance-Invariance-Covariance Regularization for Self-Supervised
Learning},
 url = {https://openreview.net/forum?id=xm6YD62D1Ub},
 year = {2022}
}

@inproceedings{grill2020byol,
 author = {Jean{-}Bastien Grill and
Florian Strub and
Florent Altch{\'{e}} and
Corentin Tallec and
Pierre H. Richemond and
Elena Buchatskaya and
Carl Doersch and
Bernardo {\'{A}}vila Pires and
Zhaohan Guo and
Mohammad Gheshlaghi Azar and
Bilal Piot and
Koray Kavukcuoglu and
R{\'{e}}mi Munos and
Michal Valko},
 bibsource = {dblp computer science bibliography, https://dblp.org},
 booktitle = {Advances in Neural Information Processing Systems 33: Annual Conference
on Neural Information Processing Systems 2020, NeurIPS 2020, December
6-12, 2020, virtual},
 editor = {Hugo Larochelle and
Marc'Aurelio Ranzato and
Raia Hadsell and
Maria{-}Florina Balcan and
Hsuan{-}Tien Lin},
 title = {Bootstrap Your Own Latent - {A} New Approach to Self-Supervised Learning},
 url = {https://proceedings.neurips.cc/paper/2020/hash/f3ada80d5c4ee70142b17b8192b2958e-Abstract.html},
 year = {2020}
}

@inproceedings{chen2020simclr,
 author = {Ting Chen and
Simon Kornblith and
Mohammad Norouzi and
Geoffrey E. Hinton},
 bibsource = {dblp computer science bibliography, https://dblp.org},
 booktitle = {Proceedings of the 37th International Conference on Machine Learning,
{ICML} 2020, 13-18 July 2020, Virtual Event},
 pages = {1597--1607},
 publisher = {{PMLR}},
 series = {Proceedings of Machine Learning Research},
 title = {A Simple Framework for Contrastive Learning of Visual Representations},
 url = {http://proceedings.mlr.press/v119/chen20j.html},
 volume = {119},
 year = {2020}
}

@inproceedings{caron2021swav,
 author = {Mathilde Caron and
Ishan Misra and
Julien Mairal and
Priya Goyal and
Piotr Bojanowski and
Armand Joulin},
 bibsource = {dblp computer science bibliography, https://dblp.org},
 booktitle = {Advances in Neural Information Processing Systems 33: Annual Conference
on Neural Information Processing Systems 2020, NeurIPS 2020, December
6-12, 2020, virtual},
 editor = {Hugo Larochelle and
Marc'Aurelio Ranzato and
Raia Hadsell and
Maria{-}Florina Balcan and
Hsuan{-}Tien Lin},
 title = {Unsupervised Learning of Visual Features by Contrasting Cluster Assignments},
 url = {https://proceedings.neurips.cc/paper/2020/hash/70feb62b69f16e0238f741fab228fec2-Abstract.html},
 year = {2020}
}

@inproceedings{he2020moco,
 author = {Kaiming He and
Haoqi Fan and
Yuxin Wu and
Saining Xie and
Ross B. Girshick},
 bibsource = {dblp computer science bibliography, https://dblp.org},
 booktitle = {2020 {IEEE/CVF} Conference on Computer Vision and Pattern Recognition,
{CVPR} 2020, Seattle, WA, USA, June 13-19, 2020},
 doi = {10.1109/CVPR42600.2020.00975},
 pages = {9726--9735},
 publisher = {{IEEE}},
 title = {Momentum Contrast for Unsupervised Visual Representation Learning},
 url = {https://doi.org/10.1109/CVPR42600.2020.00975},
 year = {2020}
}

@inproceedings{caron2021dino,
 author = {Mathilde Caron and
Hugo Touvron and
Ishan Misra and
Herv{\'{e}} J{\'{e}}gou and
Julien Mairal and
Piotr Bojanowski and
Armand Joulin},
 bibsource = {dblp computer science bibliography, https://dblp.org},
 booktitle = {2021 {IEEE/CVF} International Conference on Computer Vision, {ICCV}
2021, Montreal, QC, Canada, October 10-17, 2021},
 doi = {10.1109/ICCV48922.2021.00951},
 pages = {9630--9640},
 publisher = {{IEEE}},
 title = {Emerging Properties in Self-Supervised Vision Transformers},
 url = {https://doi.org/10.1109/ICCV48922.2021.00951},
 year = {2021}
}

@misc{mishra2022can,
 archiveprefix = {arXiv},
 author = {Shlok Mishra and Joshua Robinson and Huiwen Chang and David Jacobs and Aaron Sarna and Aaron Maschinot and Dilip Krishnan},
 eprint = {2210.16870},
 primaryclass = {cs.CV},
 title = {A simple, efficient and scalable contrastive masked autoencoder for learning visual representations},
 year = {2022}
}

@article{zhu2024msa,
  title={Teaching Masked Autoencoder With Strong Augmentations},
  author={Zhu, Rui and Bai, Yalong and Yao, Ting and Liu, Jingen and Sun, Zhenglong and Mei, Tao and Chen, Chang Wen},
  journal={IEEE Transactions on Neural Networks and Learning Systems},
  year={2024},
  publisher={IEEE}
}

@article{
chen2022bagssl,
title={Bag of Image Patch Embedding Behind the Success of Self-Supervised Learning},
author={Yubei Chen and Adrien Bardes and ZENGYI LI and Yann LeCun},
journal={Transactions on Machine Learning Research},
issn={2835-8856},
year={2023},
url={https://openreview.net/forum?id=r06xREo3QG},
note={}
}

@article{tong2023emp,
  title={Emp-ssl: Towards self-supervised learning in one training epoch},
  author={Tong, Shengbang and Chen, Yubei and Ma, Yi and Lecun, Yann},
  journal={arXiv preprint arXiv:2304.03977},
  year={2023}
}

@inproceedings{koccyiugit2023acceleratingssl,
  title={Accelerating self-supervised learning via efficient training strategies},
  author={Ko{\c{c}}yi{\u{g}}it, Mustafa Taha and Hospedales, Timothy M and Bilen, Hakan},
  booktitle={Proceedings of the IEEE/CVF winter conference on applications of computer vision},
  pages={5654--5664},
  year={2023}
}

@article{ericsson2022sslintro,
   title={Self-Supervised Representation Learning: Introduction, advances, and challenges},
   volume={39},
   ISSN={1558-0792},
   url={http://dx.doi.org/10.1109/MSP.2021.3134634},
   DOI={10.1109/msp.2021.3134634},
   number={3},
   journal={IEEE Signal Processing Magazine},
   publisher={Institute of Electrical and Electronics Engineers (IEEE)},
   author={Ericsson, Linus and Gouk, Henry and Loy, Chen Change and Hospedales, Timothy M.},
   year={2022},
   month=may, pages={42–62} }

@article{chaudhry2019er_online,
  title={On tiny episodic memories in continual learning},
  author={Chaudhry, Arslan and Rohrbach, Marcus and Elhoseiny, Mohamed and Ajanthan, Thalaiyasingam and Dokania, Puneet K and Torr, Philip HS and Ranzato, Marc'Aurelio},
  journal={arXiv preprint arXiv:1902.10486},
  year={2019}
}

@inproceedings{buzzega2020der,
 author = {Pietro Buzzega and
Matteo Boschini and
Angelo Porrello and
Davide Abati and
Simone Calderara},
 bibsource = {dblp computer science bibliography, https://dblp.org},
 booktitle = {Advances in Neural Information Processing Systems 33: Annual Conference
on Neural Information Processing Systems 2020, NeurIPS 2020, December
6-12, 2020, virtual},
 editor = {Hugo Larochelle and
Marc'Aurelio Ranzato and
Raia Hadsell and
Maria{-}Florina Balcan and
Hsuan{-}Tien Lin},
 title = {Dark Experience for General Continual Learning: a Strong, Simple Baseline},
 url = {https://proceedings.neurips.cc/paper/2020/hash/b704ea2c39778f07c617f6b7ce480e9e-Abstract.html},
 year = {2020}
}

@inproceedings{rebuffi2017icarl,
 author = {Sylvestre{-}Alvise Rebuffi and
Alexander Kolesnikov and
Georg Sperl and
Christoph H. Lampert},
 bibsource = {dblp computer science bibliography, https://dblp.org},
 booktitle = {2017 {IEEE} Conference on Computer Vision and Pattern Recognition,
{CVPR} 2017, Honolulu, HI, USA, July 21-26, 2017},
 doi = {10.1109/CVPR.2017.587},
 pages = {5533--5542},
 publisher = {{IEEE} Computer Society},
 title = {iCaRL: Incremental Classifier and Representation Learning},
 url = {https://doi.org/10.1109/CVPR.2017.587},
 year = {2017}
}

@inproceedings{zhang2022rar,
 author = {Yaqian Zhang and
Bernhard Pfahringer and
Eibe Frank and
Albert Bifet and
Nick Jin Sean Lim and
Yunzhe Jia},
 bibsource = {dblp computer science bibliography, https://dblp.org},
 booktitle = {Advances in Neural Information Processing Systems 35: Annual Conference
on Neural Information Processing Systems 2022, NeurIPS 2022, New Orleans,
LA, USA, November 28 - December 9, 2022},
 editor = {Sanmi Koyejo and
S. Mohamed and
A. Agarwal and
Danielle Belgrave and
K. Cho and
A. Oh},
 title = {A simple but strong baseline for online continual learning: Repeated
Augmented Rehearsal},
 url = {http://papers.nips.cc/paper\_files/paper/2022/hash/5ebbbac62b968254093023f1c95015d3-Abstract-Conference.html},
 year = {2022}
}

@inproceedings{goswami2024resurrecting,
  title={Resurrecting old classes with new data for exemplar-free continual learning},
  author={Goswami, Dipam and Soutif-Cormerais, Albin and Liu, Yuyang and Kamath, Sandesh and Twardowski, Bart and Van De Weijer, Joost and others},
  booktitle={Proceedings of the IEEE/CVF Conference on Computer Vision and Pattern Recognition},
  pages={28525--28534},
  year={2024}
}

@inproceedings{soutifcormerais2023comprehensive,
  title={A comprehensive empirical evaluation on online continual learning},
  author={Soutif-Cormerais, Albin and Carta, Antonio and Cossu, Andrea and Hurtado, Julio and Lomonaco, Vincenzo and Van de Weijer, Joost and Hemati, Hamed},
  booktitle={Proceedings of the IEEE/CVF International Conference on Computer Vision},
  pages={3518--3528},
  year={2023}
}

@inproceedings{mai2021scr,
 author = {Zheda Mai and
Ruiwen Li and
Hyunwoo Kim and
Scott Sanner},
 bibsource = {dblp computer science bibliography, https://dblp.org},
 booktitle = {{IEEE} Conference on Computer Vision and Pattern Recognition Workshops,
{CVPR} Workshops 2021, virtual, June 19-25, 2021},
 doi = {10.1109/CVPRW53098.2021.00398},
 pages = {3589--3599},
 publisher = {Computer Vision Foundation / {IEEE}},
 title = {Supervised Contrastive Replay: Revisiting the Nearest Class Mean Classifier
in Online Class-Incremental Continual Learning},
 url = {https://openaccess.thecvf.com/content/CVPR2021W/CLVision/html/Mai\_Supervised\_Contrastive\_Replay\_Revisiting\_the\_Nearest\_Class\_Mean\_Classifier\_in\_CVPRW\_2021\_paper.html},
 year = {2021}
}

@inproceedings{lopezpaz2022gem,
 author = {David Lopez{-}Paz and
Marc'Aurelio Ranzato},
 bibsource = {dblp computer science bibliography, https://dblp.org},
 booktitle = {Advances in Neural Information Processing Systems 30: Annual Conference
on Neural Information Processing Systems 2017, December 4-9, 2017,
Long Beach, CA, {USA}},
 editor = {Isabelle Guyon and
Ulrike von Luxburg and
Samy Bengio and
Hanna M. Wallach and
Rob Fergus and
S. V. N. Vishwanathan and
Roman Garnett},
 pages = {6467--6476},
 title = {Gradient Episodic Memory for Continual Learning},
 url = {https://proceedings.neurips.cc/paper/2017/hash/f87522788a2be2d171666752f97ddebb-Abstract.html},
 year = {2017}
}

@inproceedings{parisi2020online,
  title={Online continual learning on sequences},
  author={Parisi, German I and Lomonaco, Vincenzo},
  booktitle={Recent Trends in Learning From Data: Tutorials from the INNS Big Data and Deep Learning Conference (INNSBDDL2019)},
  pages={197--221},
  year={2020},
  organization={Springer}
}

@inproceedings{aljundi2019taskfree,
 author = {Rahaf Aljundi and
Klaas Kelchtermans and
Tinne Tuytelaars},
 bibsource = {dblp computer science bibliography, https://dblp.org},
 booktitle = {{IEEE} Conference on Computer Vision and Pattern Recognition, {CVPR}
2019, Long Beach, CA, USA, June 16-20, 2019},
 doi = {10.1109/CVPR.2019.01151},
 pages = {11254--11263},
 publisher = {Computer Vision Foundation / {IEEE}},
 title = {Task-Free Continual Learning},
 url = {http://openaccess.thecvf.com/content\_CVPR\_2019/html/Aljundi\_Task-Free\_Continual\_Learning\_CVPR\_2019\_paper.html},
 year = {2019}
}

@article{cossu2022pretraining,
  title={Continual pre-training mitigates forgetting in language and vision},
  author={Cossu, Andrea and Carta, Antonio and Passaro, Lucia and Lomonaco, Vincenzo and Tuytelaars, Tinne and Bacciu, Davide},
  journal={Neural Networks},
  volume={179},
  pages={106492},
  year={2024},
  publisher={Elsevier}
}

@inproceedings{yu2023scale,
  title={Scale: Online self-supervised lifelong learning without prior knowledge},
  author={Yu, Xiaofan and Guo, Yunhui and Gao, Sicun and Rosing, Tajana},
  booktitle={Proceedings of the IEEE/CVF Conference on Computer Vision and Pattern Recognition},
  pages={2484--2495},
  year={2023}
}

@inproceedings{purushwalkam2022minred,
 address = {Cham},
 author = {Purushwalkam, Senthil
and Morgado, Pedro
and Gupta, Abhinav},
 booktitle = {Computer Vision -- ECCV 2022},
 editor = {Avidan, Shai
and Brostow, Gabriel
and Ciss{\'e}, Moustapha
and Farinella, Giovanni Maria
and Hassner, Tal},
 isbn = {978-3-031-19809-0},
 pages = {702--721},
 publisher = {Springer Nature Switzerland},
 title = {The Challenges of Continuous Self-Supervised Learning},
 year = {2022}
}

@inproceedings{fini2022cassle,
 author = {Enrico Fini and
Victor G. Turrisi da Costa and
Xavier Alameda{-}Pineda and
Elisa Ricci and
Karteek Alahari and
Julien Mairal},
 bibsource = {dblp computer science bibliography, https://dblp.org},
 booktitle = {{IEEE/CVF} Conference on Computer Vision and Pattern Recognition,
{CVPR} 2022, New Orleans, LA, USA, June 18-24, 2022},
 doi = {10.1109/CVPR52688.2022.00940},
 pages = {9611--9620},
 publisher = {{IEEE}},
 title = {Self-Supervised Models are Continual Learners},
 url = {https://doi.org/10.1109/CVPR52688.2022.00940},
 year = {2022}
}

@article{cha2023sycon,
  title={Sy-CON: Symmetric Contrastive Loss for Continual Self-Supervised Representation Learning},
  author={Cha, Sungmin and Moon, Taesup},
  journal={arXiv e-prints},
  pages={arXiv--2306},
  year={2023}
}

@inproceedings{gomezvilla2022pfr,
 author = {Alex Gomez{-}Villa and
Bartlomiej Twardowski and
Lu Yu and
Andrew D. Bagdanov and
Joost van de Weijer},
 bibsource = {dblp computer science bibliography, https://dblp.org},
 booktitle = {{IEEE/CVF} Conference on Computer Vision and Pattern Recognition Workshops,
{CVPR} Workshops 2022, New Orleans, LA, USA, June 19-20, 2022},
 doi = {10.1109/CVPRW56347.2022.00432},
 pages = {3866--3876},
 publisher = {{IEEE}},
 title = {Continually Learning Self-Supervised Representations with Projected
Functional Regularization},
 url = {https://doi.org/10.1109/CVPRW56347.2022.00432},
 year = {2022}
}

@inproceedings{gomezvilla2023pocon,
  title={Plasticity-optimized complementary networks for unsupervised continual learning},
  author={Gomez-Villa, Alex and Twardowski, Bartlomiej and Wang, Kai and Van de Weijer, Joost},
  booktitle={Proceedings of the IEEE/CVF winter conference on applications of computer vision},
  pages={1690--1700},
  year={2024}
}

@article{cignoni2025cmp,
  title={Replay-free Online Continual Learning with Self-Supervised MultiPatches},
  author={Cignoni, Giacomo and Cossu, Andrea and Gomez-Villa, Alex and van de Weijer, Joost and Carta, Antonio},
  journal={arXiv preprint arXiv:2502.09140},
  year={2025}
}

@INPROCEEDINGS{cignoni2025cla,
SerialNo={14},
  title = 	 {CLA: Latent Alignment for Online Continual Self-Supervised Learning},
  author =       {Cignoni, Giacomo and Cossu, Andrea and Gomez-Villa, Alexandra and Weijer, Joost van de and Carta, Antonio},
  booktitle = 	 {Proceedings of The 4th Conference on Lifelong Learning Agents},
  pages = 	 {756--775},
  year = 	 {2026},
  volume = 	 {330},
  series = 	 {Proceedings of Machine Learning Research},
  month = 	 {11--14 Aug},
  publisher =    {PMLR},
  url = 	 {https://proceedings.mlr.press/v330/cignoni26a.html},
}

@article{cignoni2026solar,
  title={Preventing Latent Rehearsal Decay in Online Continual SSL with SOLAR},
  author={Cignoni, Giacomo and Magistri, Simone and Bagdanov, Andrew D and Carta, Antonio},
  journal={arXiv preprint arXiv:2604.10586},
  year={2026}
}

@article{krizhevsky2009cifar,
  title={Learning multiple layers of features from tiny images},
  author={Krizhevsky, Alex and Hinton, Geoffrey and others},
  year={2009},
  publisher={Toronto, ON, Canada}
}

@inproceedings{lin2021clear,
 author = {Lin, Zhiqiu and Shi, Jia and Pathak, Deepak and Ramanan, Deva},
 booktitle = {Thirty-fifth Conference on Neural Information Processing Systems Datasets and Benchmarks Track},
 title = {The CLEAR Benchmark: Continual LEArning on Real-World Imagery},
 year = {2021}
}

@inproceedings{dosovitskiy2021vit,
 author = {Alexey Dosovitskiy and
Lucas Beyer and
Alexander Kolesnikov and
Dirk Weissenborn and
Xiaohua Zhai and
Thomas Unterthiner and
Mostafa Dehghani and
Matthias Minderer and
Georg Heigold and
Sylvain Gelly and
Jakob Uszkoreit and
Neil Houlsby},
 bibsource = {dblp computer science bibliography, https://dblp.org},
 booktitle = {9th International Conference on Learning Representations, {ICLR} 2021,
Virtual Event, Austria, May 3-7, 2021},
 publisher = {OpenReview.net},
 title = {An Image is Worth 16x16 Words: Transformers for Image Recognition
at Scale},
 url = {https://openreview.net/forum?id=YicbFdNTTy},
 year = {2021}
}

@inproceedings{deng2009imagenet,
 author = {Jia Deng and
Wei Dong and
Richard Socher and
Li{-}Jia Li and
Kai Li and
Fei{-}Fei Li},
 bibsource = {dblp computer science bibliography, https://dblp.org},
 booktitle = {2009 {IEEE} Computer Society Conference on Computer Vision and Pattern
Recognition {(CVPR} 2009), 20-25 June 2009, Miami, Florida, {USA}},
 doi = {10.1109/CVPR.2009.5206848},
 pages = {248--255},
 publisher = {{IEEE} Computer Society},
 title = {ImageNet: {A} large-scale hierarchical image database},
 url = {https://doi.org/10.1109/CVPR.2009.5206848},
 year = {2009}
}

@article{alain2018probing,
  title={Understanding intermediate layers using linear classifier probes},
  author={Alain, Guillaume and Bengio, Yoshua},
  journal={arXiv preprint arXiv:1610.01644},
  year={2016}
}

@inproceedings{gomez2024exemplar,
 author = {Gomez-Villa, Alex and Goswami, Dipam and Wang, Kai and Bagdanov, Andrew D and Twardowski, Bartlomiej and van de Weijer, Joost},
 booktitle = {European Conference on Computer Vision},
 organization = {Springer},
 pages = {473--490},
 title = {Exemplar-free continual representation learning via learnable drift compensation},
 year = {2024}
}

@article{yu2020mcr,
  title={Learning diverse and discriminative representations via the principle of maximal coding rate reduction},
  author={Yu, Yaodong and Chan, Kwan Ho Ryan and You, Chong and Song, Chaobing and Ma, Yi},
  journal={Advances in neural information processing systems},
  volume={33},
  pages={9422--9434},
  year={2020}
}

@article{ma2007datacoding,
  title={Segmentation of multivariate mixed data via lossy data coding and compression},
  author={Ma, Yi and Derksen, Harm and Hong, Wei and Wright, John},
  journal={IEEE transactions on pattern analysis and machine intelligence},
  volume={29},
  number={9},
  pages={1546--1562},
  year={2007},
  publisher={IEEE}
}

@article{qin2023reformulating,
  title={Reformulating graph kernels for self-supervised space-time correspondence learning},
  author={Qin, Zheyun and Lu, Xiankai and Liu, Dongfang and Nie, Xiushan and Yin, Yilong and Shen, Jianbing and Loui, Alexander C},
  journal={IEEE Transactions on Image Processing},
  volume={32},
  pages={6543--6557},
  year={2023},
  publisher={IEEE}
}

@inproceedings{wang2023visual,
title={Visual Recognition with Deep Nearest Centroids},
author={Wenguan Wang and Cheng Han and Tianfei Zhou and Dongfang Liu},
booktitle={The Eleventh International Conference on Learning Representations },
year={2023}
}

@inproceedings{rim2025protodepth,
  title={Protodepth: Unsupervised continual depth completion with prototypes},
  author={Rim, Patrick and Park, Hyoungseob and Gangopadhyay, Suchisrit and Zeng, Ziyao and Chung, Younjoon and Wong, Alex},
  booktitle={2025 IEEE/CVF Conference on Computer Vision and Pattern Recognition (CVPR)},
  pages={6304--6316},
  year={2025},
  organization={IEEE}
}

@inproceedings{liang2024inflora,
  title={Inflora: Interference-free low-rank adaptation for continual learning},
  author={Liang, Yan-Shuo and Li, Wu-Jun},
  booktitle={2024 IEEE/CVF Conference on Computer Vision and Pattern Recognition (CVPR)},
  pages={23638--23647},
  year={2024},
  organization={IEEE}
}

@inproceedings{wu2025sdlora,
  title={Sd-lora: Scalable decoupled low-rank adaptation for class incremental learning},
  author={Wu, Yichen and Piao, Hongming and Huang, Long-Kai and Wang, Renzhen and Li, Wanhua and Pfister, Hanspeter and Meng, Deyu and Ma, Kede and Wei, Ying},
  booktitle={International Conference on Learning Representations},
  volume={2025},
  pages={58337--58353},
  year={2025}
}

@inproceedings{he2025cllora,
  title={CL-LoRA: Continual low-rank adaptation for rehearsal-free class-incremental learning},
  author={He, Jiangpeng and Duan, Zhihao and Zhu, Fengqing},
  booktitle={2025 IEEE/CVF Conference on Computer Vision and Pattern Recognition (CVPR)},
  pages={30534--30544},
  year={2025},
  organization={IEEE}
}

@inproceedings{magistri2024efc,
  title={Elastic feature consolidation for cold start exemplar-free incremental learning},
  author={Magistri, Simone and Trinci, Tomaso and van de Weijer, Joost and Bagdanov, Andrew and others},
  booktitle={International Conference on Learning Representations},
  volume={2024},
  pages={31909--31931},
  year={2024}
}

@article{rypesc2024adagauss,
  title={Task-recency bias strikes back: Adapting covariances in exemplar-free class incremental learning},
  author={Rype{\'s}{\'c}, Grzegorz and Cygert, Sebastian and Trzci{\'n}ski, Tomasz and Twardowski, Bart{\l}omiej},
  journal={Advances in Neural Information Processing Systems},
  volume={37},
  pages={63268--63289},
  year={2024}
}

@inproceedings{
xu2026bycic,
title={Two-Way Is Better Than One: Bidirectional Alignment with Cycle Consistency for Exemplar-Free Class-Incremental Learning},
author={Hongye Xu and Bartosz Krawczyk},
booktitle={The Fourteenth International Conference on Learning Representations},
year={2026},
url={https://openreview.net/forum?id=7UfZAxKo5K}
}

@inproceedings{liu2025cclip,
  title={C-clip: Multimodal continual learning for vision-language model},
  author={Liu, Wenzhuo and Zhu, Fei and Wei, Longhui and Tian, Qi},
  booktitle={International Conference on Learning Representations},
  volume={2025},
  pages={46461--46477},
  year={2025}
}

@inproceedings{wu2025gift,
  title={Synthetic data is an elegant gift for continual vision-language models},
  author={Wu, Bin and Shi, Wuxuan and Wang, Jinqiao and Ye, Mang},
  booktitle={2025 IEEE/CVF Conference on Computer Vision and Pattern Recognition (CVPR)},
  pages={2813--2823},
  year={2025},
  organization={IEEE}
}

\appendix

\section{Augmentations and Patches Details}
\label{sec:augmentations}
\begin{table*}[b]
\centering
\small
\caption{Augmentation configurations.
$p$ denotes the probability of applying an operation. Crop scale is the target fraction of the input image area. Color-jitter tuples list brightness, contrast, saturation, and hue,
respectively.}
\label{tab:augmentations}
\begin{tabularx}{\textwidth}{@{}lXX@{}}
\toprule
Operation & Standard & Multipatch \\
\midrule
Random resized crop & Crop scale $\in [0.2,1.0]$ & Fixed crop scale $= 0.25$ \\
Horizontal flip & $p=0.5$ & $p=0.5$ \\
Color jitter & $(0.4,0.4,0.2,0.1)$, $p=0.8$ & $(0.4,0.4,0.4,0.2)$, $p=0.8$ \\
Grayscale & $p=0.2$ & $p=0.2$ \\
Blur & --- & $p=0.1$ \\
Solarization & --- & $p=0.1$ \\
\bottomrule
\end{tabularx}
\end{table*}
We describe the standard and multipatch augmentation pipelines in
Table~\ref{tab:augmentations}. Transformations are applied in the listed
order.
Both pipelines resize each sampled crop to $32\times32$ pixels for CIFAR-10
and CIFAR-100, and to $224\times224$ pixels for ImageNet, ImageNet-100, and
CLEAR100. For multipatch, we employ the same augmentation protocol as~\cite{tong2023emp}.

\revise{
Table~\ref{tab:cmp_aug_replay} shows the effect of applying the CMP multipatch augmentation protocol to conventional Reservoir ER, keeping the standard number of views ($N=2$).
The results are mixed. On CIFAR-100, the multipatch augmentations match or degrade performance (by up to 4.6 points for BYOL). On ImageNet100, they degrade SimSiam (39.5 $\rightarrow$ 35.9) but improve BYOL (+1.3) and SimCLR (+3.1).
In all cases, Reservoir ER with multipatch augmentations remains well below CMP, so the augmentation protocol alone does not explain CMP's gains.
We hypothesize that the small, fixed crop scale (0.25) is less suited to a pair of views: each patch covers only a fraction of the image, so two such patches may not capture enough of its content. With many patches per image, as in CMP, their union covers the image much better.
}
\begin{table}[t]
    \caption{\revise{Impact of CMP Multipatch augmentation protocol}}
    \label{tab:cmp_aug_replay}
    \centering
    \resizebox{\linewidth}{!}{
    \begin{tabular}{lcccccc}
        \toprule
         & \multicolumn{2}{c}{SimSiam} & \multicolumn{2}{c}{BYOL} & \multicolumn{2}{c}{SimCLR} \\
         \cmidrule(lr){2-3} \cmidrule(lr){4-5} \cmidrule(lr){6-7}
         \textsc{Method} & CIFAR100 & ImgN100 & CIFAR100 & ImgN100 & CIFAR100 & ImgN100 \\
         \midrule
         Reservoir ER & $27.6 \pm {\scriptstyle 0.4}$ & $39.5 \pm {\scriptstyle 0.5}$ & $32.0 \pm {\scriptstyle 0.1}$ & $40.3 \pm {\scriptstyle 0.7}$ & $34.8 \pm {\scriptstyle 0.4}$ & $37.3 \pm {\scriptstyle 0.4}$ \\
         \begin{tabular}[c]{@{}l@{}}Reservoir ER\\ \hspace{1em}+ Multipatch Augm.\end{tabular} & $27.4 \pm {\scriptstyle 0.1}$ & $	35.9 \pm {\scriptstyle 0.6}$ & $27.4 \pm {\scriptstyle 1.0}$ & $41.6 \pm {\scriptstyle 0.1}$ & $31.9 \pm {\scriptstyle 0.7}$ & $40.4 \pm {\scriptstyle 1.0}$ \\
         \textbf{CMP} & $\mathbf{36.9} \pm {\scriptstyle \mathbf{0.6}}$ & $\mathbf{42.1} \pm {\scriptstyle \mathbf{1.5}}$ & $\mathbf{40.2} \pm {\scriptstyle \mathbf{0.6}}$ & $\mathbf{49.3} \pm {\scriptstyle \mathbf{0.4}}$ & $\mathbf{41.1} \pm {\scriptstyle \mathbf{0.2}}$ & $\mathbf{48.0} \pm {\scriptstyle \mathbf{1.1}}$ \\
         \bottomrule
    \end{tabular}
    }
\end{table}

\section{Experiments on SimCLR with ViT Backbone}
\label{sec:cmp_vit}
\begin{table}[b] 
    \caption{Experiments with SimCLR SSL loss and ViT-Tiny backbone.}
    \label{tab:cmp_vit}
    \centering
    \begin{tabular}{cc}
        \toprule
         \textsc{Method} & ImageNet100 \\
         \midrule
         \emph{i.i.d.} & $21.1 \pm {\scriptstyle 0.6}$\\
         Reservoir ER & $22.1 \pm {\scriptstyle 0.2}$\\
         \textbf{CMP} & $\mathbf{28.8} \pm {\scriptstyle \mathbf{1.4}}$\\
         \bottomrule
    \end{tabular}
\end{table}
Table~\ref{tab:cmp_vit} reports results for OCSSL experiments using a ViT-Tiny backbone (same as the one used for CMP-MAE experiments in Sec~\ref{sec:experiments_cmp_mae}) paired with SimCLR training loss.
We included CMP and two baselines: Reservoir ER and an i.i.d. multi-epoch offline baseline, trained with the same protocol as~\cite{cignoni2025cla} that ensures same computational budget as the other methods.

Overall, ViT results are inferior to the ones obtained with a ResNet-18 backbone (see Tab.~\ref{tab:results-b200}, indicating that a convolutional backbone is preferable in our scenario.
Similarly to~\cite{cignoni2025cla}, we find that i.i.d. scores lower even than ER.
Again, CMP surpasses all baselines in this scenario, proving that its effectiveness is not dependent on backbone or SSL loss.

\begin{table}[t]
    \caption{\revise{Impact of the TCR loss applied to Experience Replay.}}
    \label{tab:tcr_replay}
    \centering
    \resizebox{\linewidth}{!}{
    \begin{tabular}{lcccccc}
        \toprule
         & \multicolumn{2}{c}{SimSiam} & \multicolumn{2}{c}{BYOL} & \multicolumn{2}{c}{SimCLR} \\
         \cmidrule(lr){2-3} \cmidrule(lr){4-5} \cmidrule(lr){6-7}
         \textsc{Method} & CIFAR100 & ImgN100 & CIFAR100 & ImgN100 & CIFAR100 & ImgN100 \\
         \midrule
         Reservoir ER & $27.6 \pm {\scriptstyle 0.4}$ & $39.5 \pm {\scriptstyle 0.5}$ & $32.0 \pm {\scriptstyle 0.1}$ & $40.3 \pm {\scriptstyle 0.7}$ & $34.8 \pm {\scriptstyle 0.4}$ & $37.3 \pm {\scriptstyle 0.4}$ \\
         Reservoir ER + $\mathcal{L}_{TCR}$ & $29.9 \pm {\scriptstyle 0.2}$ & $38.2 \pm {\scriptstyle 0.0}$ & $37.5 \pm {\scriptstyle 0.2}$ & $38.3 \pm {\scriptstyle 0.1}$ & $38.7 \pm {\scriptstyle 0.3}$ & $40.0 \pm {\scriptstyle 0.3}$ \\
         \textbf{CMP} & $\mathbf{36.9} \pm {\scriptstyle \mathbf{0.6}}$ & $\mathbf{42.1} \pm {\scriptstyle \mathbf{1.5}}$ & $\mathbf{40.2} \pm {\scriptstyle \mathbf{0.6}}$ & $\mathbf{49.3} \pm {\scriptstyle \mathbf{0.4}}$ & $\mathbf{41.1} \pm {\scriptstyle \mathbf{0.2}}$ & $\mathbf{48.0} \pm {\scriptstyle \mathbf{1.1}}$ \\
         \bottomrule
    \end{tabular}
    }
\end{table}

\section{\revise{TCR Loss Impact on Replay}}
\label{sec:tcr-replay}
\revise{
Table~\ref{tab:tcr_replay} reports the effect of adding the TCR loss (Eq.~\ref{eq:tcr_loss}) to conventional Reservoir ER.
The results are mixed. On CIFAR-100, the TCR loss improves all three SSL methods; on ImageNet100, however, it degrades performance for SimSiam and BYOL, while still improving SimCLR.
In every setting, Reservoir ER with the TCR loss remains well below CMP.
This indicates that the TCR loss alone does not explain CMP's advantage over replay-based methods, and suggests that its tendency to spread embeddings across multiple directions is most effective when combined with multi-patch training.
}










\end{document}